\documentclass[12pt]{article}
\usepackage{openwork}

\usepackage[hidelinks, colorlinks=true, linkcolor=blue, citecolor=blue, urlcolor=blue]{hyperref}
\usepackage{etoc}

\usepackage{graphicx}
\usepackage{float} 

\usepackage{multirow}
\usepackage{longtable}
\usepackage{booktabs}
\usepackage{array}
\usepackage{xcolor}
\usepackage{colortbl}

\usepackage[font={footnotesize,sf},labelfont=bf,justification=justified]{caption}
\usepackage{helvet}

\usepackage{gb4e} % for linguistic examples
\noautomath % solve the problems of clash between gb4e and citation

\newcommand{\titletext}{Human-like recursion difficulty without human-like memory constraints}
\title{\titletext}

\author[1,2,7]{Yuhan Zhang}
\author[3]{Advay Aravind}
\author[4]{Andrew Lampinen}
\author[5]{Cyn Fang}
\author[5]{Edward Gibson}
\author[1,2,6]{Cory Shain}
\affil[1]{Department of Linguistics, Stanford University}
\affil[2]{Stanford BIO-X Institute}
\affil[3]{Department of Computer Science, Stanford University}
\affil[4]{Anthropic}
\affil[5]{Department of Brain and Cognitive Sciences, Massachusetts Institute of Technology}
\affil[6]{Wu Tsai Neurosciences Institute, Stanford University}
\affil[7]{Corresponding email: yuhanczhang@gmail.com}
\date{}

\begin{document}

\maketitle

\begin{refsection}
    
\section*{Abstract}

This sentence which the unfortunate reader that we are tormenting is struggling to understand exemplifies a central puzzle in human language processing. Most, if not all, languages allow recursion, in the form of nested (center-embedded) clauses like those in the preceding sentence. Yet center-embedding quickly leads to severe processing difficulty. There are two competing explanations of this effect: a memory account (center-embeddings tax working memory resources) and a statistical account (center-embeddings are rare and unexpected). These accounts differ in their predictions about whether a larger working memory capacity would (memory account) or would not (statistical account) unlock deep recursion abilities. This prediction is hard to test in humans because working memory capacity is not very malleable. Here we reasoned that Transformer language models (LMs) offer a useful substitute that simulates human linguistic competence under qualitatively weaker constraints on working memory capacity. We therefore asked whether LMs show human-like recursion difficulty without human-like memory constraints. Across a range of comparative human-LM experiments, we found that the answer is ``yes'': LMs struggled to incrementally complete or parse deeply recursive sentences in ways that qualitatively mirrored human errors. By contrast, even small LMs such as GPT 2 (small) could be directly trained with limited data to show super-human center-embedding abilities. We conclude that human center-embedding difficulty is best explained by statistical exposure, not memory limits.

\vspace{2em}

\section*{Introduction}

\begin{figure}[h]
    \begin{center}
        \includegraphics[width=0.6\textwidth]{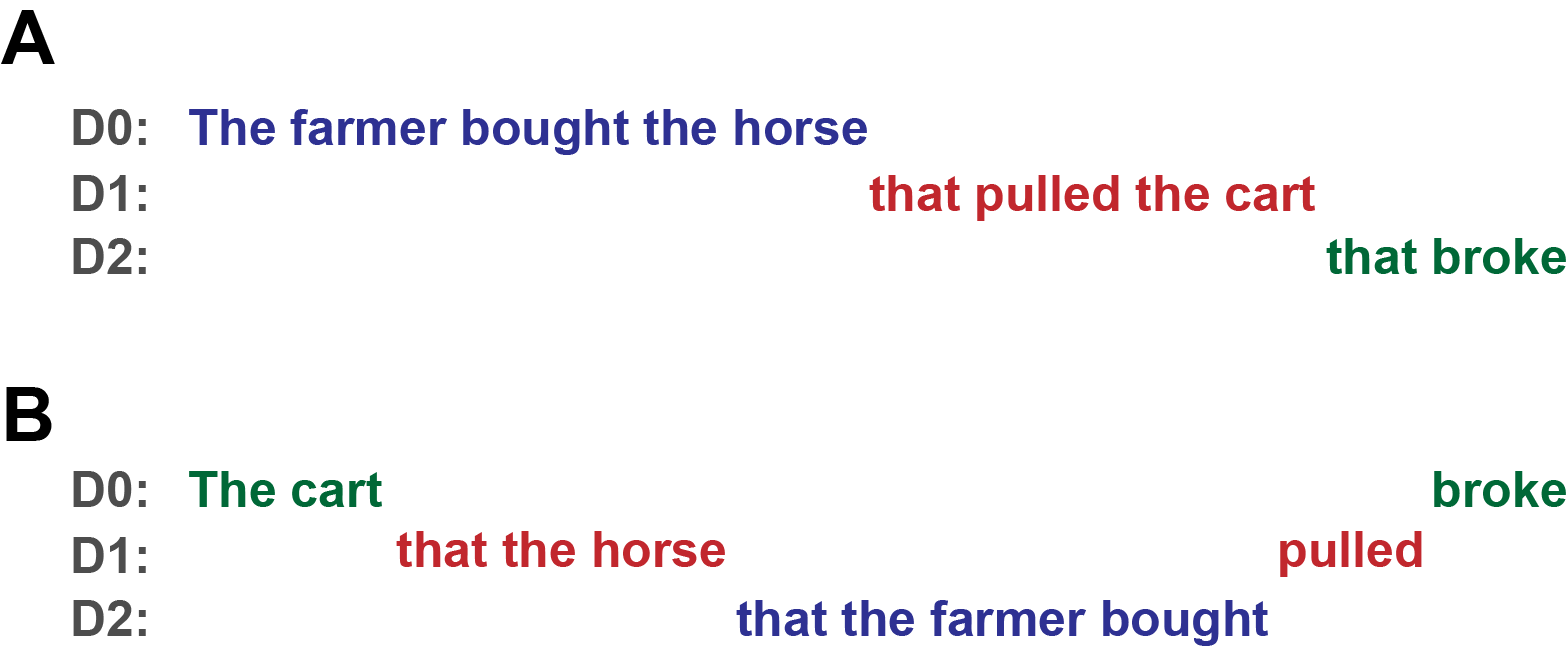}
    \end{center}
    \caption{Examples of two different types of recursively nested clauses in English. \textbf{A.} Under \textit{tail-recursion}, the clause at the next depth (e.g., D1) is embedded at the edge of the clause above it (e.g., D0). \textbf{B.} Under \textit{center-embedding}, the clause at the next depth is embedded into the middle of the clause above it. Center-embedding is known to create much greater processing difficulty for humans than tail-recursion.}
    \label{fig:example}
\end{figure}

Language allows recursion, which can lead to nested sentence-like phrases or \textit{clauses} (\textbf{Figure~\ref{fig:example}}).
Recursion is argued to be ubiquitous, if not universal, among human languages, absent from all other forms of animal communication, and central to language's ability to make ``infinite use of finite means'' \parencite{Humboldt1988-HUMOLT} in conveying almost any thought \parencite{Chomsky1957-qd,Chomsky1965-us,Hauser2002-im,Fitch2005-va,Soschen2008-kl,Watumull2012-rq,Berwick2013-of,Watumull2014-pp,Bolhuis2014-tj,Dehaene2015-om,Dehaene2022-hu}.
Although the details of this picture are contested \parencite{christiansen1999toward,Everett2005-sk,Gentner2006-gp,evans2009myth,Everett2012-mw,Jin2018-dn,Ferrigno2020-pn,De-Gregorio2025-ry}, it is widely agreed that not all linguistic recursion is created equal \parencite{miller1963finitary,karlsson2007constraints}.
A \textit{tail-recursive} structure (\textbf{Figure~\ref{fig:example}A}) embeds a clause below at the edge of the clause above, causing little processing difficulty even at multiple recursion depths.
By contrast, a semantically matched \textit{center-embedded} structure (\textbf{Figure~\ref{fig:example}B}) embeds a clause below into the middle of the clause above, causing severe processing difficulty at only one or two recursion depths. 

In practice, humans make use of linguistic center-embeddings far less than they could, assuming a mental recursive grammar that generates unboundedly deep recursive structures \parencite{karlsson2007constraints}. 
This \textit{center-embedding difficulty} effect has been known for decades \parencite{miller1963finitary,miller_free_1964} and is widely taken to reflect some sort of constraint on the incremental (real-time moment-by-moment) processing of language by the mind.
But debate exists about what the relevant constraint is.
The dominant view \parencite{miller1963finitary,bever1970cognitive,Kimball1973-jd,Frazier1985-gf,Abney1991-jr,Resnik1992-ca,Gibson1991-ld,Gibson1999-es,Gibson2000-pp,Lewis2005-bz,van-Schijndel2013-ze,Rasmussen2018-tq}, which we will call the \textit{memory account}, is that center-embedding effects arise from constraints on human syntactic working memory (WM) capacity.
As shown in \textbf{Figure~\ref{fig:example}B}, a center-embedding forces the processor to ``set aside'' the current incomplete clause in WM so that a new one can be initiated within it, potentially \textit{ad infinitum} in the presence of recursion.
Under the memory account, these incomplete clauses are maintained in a memory store until they can be composed, and recursive center-embedding rapidly exceeds the capacity of store, leading to catastrophic failure in sentence planning (production) or parsing (comprehension).
However, an alternative \textit{statistical account} proposes instead that center-embedding effects are largely statistical in nature \parencite{christiansen1992non,christiansen1999toward,Christiansen2001-qf,christiansen2009usage,Engelmann2009-rd,Vasishth2010-et,Frank2016-pf,Futrell2017-gr}: deep center-embeddings are vanishingly rare and thus unlikely from the perspective of a statistical learner, and unlikely words and structures are independently known to create difficulties for language comprehension \parencite{bever1970cognitive,Kutas1980-gb,Hale2001-da,Norris2006-wb,Levy2008-pk,Staub2015-gz,Shain2024-cl} and production \parencite{Jaeger2010-cu,Brysbaert2018-jt,Dammalapati2019-pk,Futrell2023-el,Futrell2024-cd}.
This view can also be seen as a special case of recent general arguments that putative WM effects in human sentence processing are underlyingly statistical \parencite{Levy2008-pk,Futrell2017-gr,Futrell2020-sr,Hahn2022-ux}.

\begin{figure}[h]
    \centering
    \includegraphics[width=0.6\linewidth]{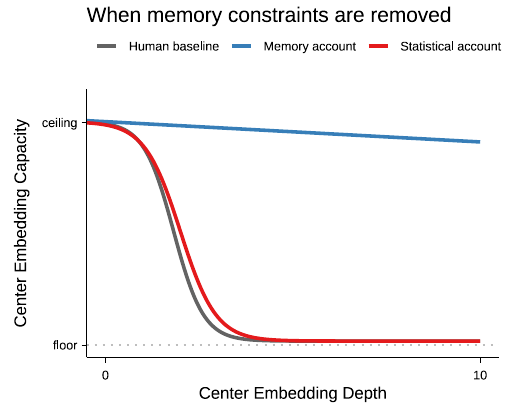}
    \caption{Theoretical predictions from the \textit{memory account} (blue) vs. the \textit{statistical account} (red) for center-embedding capacity when working memory constraints are relaxed/removed. The memory account predicts that lifting the memory constraints would unlock qualitatively greater center-embedding capacity, possibly with some decline in performance as a function of depth due to non-WM-related performance factors. The statistical account predicts that center-embedding capacity would be largely unaffected by WM capacity. The \textit{human baseline} is shown in grey, representing humans' actual performance.}
    \label{fig:theory_prediction}
\end{figure}

These two accounts make the same prediction: humans will struggle with center-embeddings.
This prediction has abundant empirical support \parencite{miller1963finitary,miller_free_1964,Gibson1999-es,Gibson2000-pp}.
However, a motivating insight behind our study is that they make different (counterfactual) predictions about what would happen if human WM capacity constraints were relaxed (\textbf{Figure~\ref{fig:theory_prediction}}).
Under the memory account, larger WM would unlock deeper center-embedding abilities by reducing the memory pressures that putatively cause center-embedding difficulty.
But an individual's WM capacity has little immediate influence on their linguistic environment.
Thus, the statistical account predicts that center-embedding difficulty would persist unchanged, because the statistics that give rise to this difficulty would be unaffected by the change in WM capacity.

A direct test of these predictions is currently out of reach: we have no feasible method to substantially alter either the WM capacities or the linguistic experiences of human adults \parencite{baddeley2012working,melby-lervag_working_2016}.
However, we reason that a close approximation to this hypothetical experiment already exists in the form of Transformer-based \parencite{vaswani2017attention} language models (LMs).
In particular, LMs show strong mastery of the fundamentals of human language structure \parencite{Tenney2019-sp,Warstadt2020-gp,Gauthier2020-bi,Wang2019-yv,Piantadosi2023-tt,Hu2024-yl,Rozner2026-ic,Jones2026-bh} and are exposed to similar statistics by training primarily on human-generated language \parencite{brown2020fewshot,Gao2020-ws,Rafailov2023-bd,Liu2025-uk}---albeit in greater quantity \parencite{Kaplan2020-ar,Warstadt2023-qn,Frank2023-zr}.
Moreover, we argue that LMs are much less WM-constrained than humans, for the following reasons.
First, Transformer LMs have direct access to many thousands of tokens (roughly, words) of context \parencite{Dao2022-ne,Yang2024-iz,Lu2025-nc}, far more than a typical human could possibly retain in memory \parencite{miller1956magical,cowan2001magical}.
Second, recent LMs show dramatically super-human performance in standard WM tasks \parencite{delangis2026strongmemory,schug2026wm,Wang2026-yb}.
Third, LMs have been shown to be able to approximate deeply recursive functions well beyond what is plausible for humans when directly trained to do so, both in theory \parencite{Yao2021-oy} and in synthetic simulations \parencite{Zhang2024-lm,Murty2023-fy}.
Thus, LMs offer an appropriate model system for this question: they closely approximate human linguistic abilities in the absence of human-like WM capacity constraints.

The critical question we therefore set out to answer was whether LMs show qualitatively \textit{super-human} center-embedding ability, as predicted by the memory account, or qualitatively \textit{human-like} center-embedding ability, as predicted by the statistical account.
In other words, unlike most recent human-LM comparisons that seek to test whether LMs possess a human-like \textit{ability} \parencite{Linzen2016-zr,Warstadt2020-gp,Gauthier2020-bi,Bubeck2023-dd,Kosinski2024-xv,Li2024-nn,Kurch2024-ew,Goldberg2025-ct,Jones2026-bh,ARC-Prize-Foundation2026-jr}, we join a small handful of recent studies seeking to test whether LMs possess a human-like \textit{deficit} \parencite{Zhang2023-cj,Lampinen2024-sn}, in order to arbitrate between existing theories based on their competing empirical predictions.
To do so, we conducted systematic comparisons between humans (n = 463) and Transformer LMs (15 models from six families) across tasks targeting incremental center-embedding production and comprehension.

Our work expands on and complements two prior streams of computational modeling.
First, our work expands on a long tradition of using recurrent neural networks (RNNs) as models of center-embedding difficulty \parencite{Elman1991-sa,Elman1993-qg,christiansen1999toward,christiansen2009usage,lakretz2021can}.
The primary focus of this RNN literature is a different but related question about whether the appearance of recursion can arise from simple associative networks.
Because such networks remain quite memory-constrained (by the fixed-dimensional RNN hidden state) and were usually trained with simple artificial languages, our goal of differentiating the memory and statistical accounts is better served by our approach of using WM-unconstrained large Transformer LMs trained on real-world data.
Second, our work expands on recent studies asking whether Transformer LMs achieve human parity on ecologically realistic levels of center-embedding (e.g., two nested relative clauses) \parencite{lakretz2021mechanisms,Lakretz2022-sa,Lampinen2024-pm,Dabkowski2023-kp,Begus2025-xp}.
Although LMs in such tests outperform humans \parencite{Lampinen2024-pm}, it is difficult to determine on the basis of shallow center embeddings whether this result reflects a qualitative leap in center-embedding performance due to greater LM WM capacity, or an incremental gain in performance due to e.g., LMs' vastly larger training data (and thus, greater statistical experience with center-embedding constructions).
Our study attempts to push this kind of model evaluation beyond the realm of human ability (e.g., ten nested relative clauses), in order to obtain clearer signal on the key empirical difference between the memory and statistical accounts.

We ourselves launched this study expecting to find evidence consistent with the memory account, for three reasons.
First, in prior work, members of our team have argued for a causal influence of WM on processing difficulty, including in center-embedding cases \parencite{Gibson1991-ld,Gibson1999-es,Gibson2000-pp,Shain2022-qn}.
Second, Transformer LMs excel across diverse linguistic evaluations \parencite{Wang2018-so,Tenney2019-sp,Wang2019-yv,Hewitt2019-cu,Gauthier2020-bi,Boguraev2025-zj,Rozner2025-pp,Rozner2026-ic}, including offline (whole-sentence, as opposed to online or incremental word-by-word) analyses of center-embeddings \parencite{Dabkowski2023-kp,Begus2025-xp}, which hints that these abilities might extend to incremental center-embedding processing.
Third, despite prior arguments to the contrary \parencite{lakretz2021mechanisms,Lakretz2022-sa}, recent work from our team indicates that LMs are at least at parity with humans on incremental comprehension of center-embeddings \parencite{Lampinen2024-pm}, leading naturally to the possibility that their center-embedding abilities may in fact go substantially beyond those of humans, as predicted by the memory account.

Nonetheless, to anticipate our key result, what we found pointed systematically in the opposite direction.
Across evaluations of incremental production and comprehension of center-embeddings, both pretrained (``base'') and post-trained LMs struggled to complete or parse deeply center-embedded sentences.
These struggles were qualitatively similar to those exhibited by human participants.
Importantly, these performance difficulties in LMs were restricted to the context of \textit{incremental sentence processing}.
When post-trained LMs performed an ``offline'' version of our tasks in which they were required to complete or parse deeply center-embedded sentences with thought tokens and inference-time scaling \parencite{Nye2021-kp,Schick2023-wh,wei2022chain} (effectively giving them a long-context workspace with which to solve the problem, analogous to asking a human to complete a deeply center-embedded sentence given pen, paper, and unbounded time), the models were highly accurate.
This indicates that the models possessed the linguistic competence needed to generalize deep recursion but struggled to deploy this knowledge in real time. 
Moreover, we found that LMs' difficulties with incremental recursion processing were contingent on their training statistics: even a weak LM (e.g., GPT-2 small \parencite{Radford2019-bh}) could be finetuned on limited data to show substantially super-human center-embedding processing ability.
This indicates that LMs' struggles with recursion processing follow primarily from the nature of the linguistic evidence on which they were trained, rather than from any intrinsic limitations of the Transformer architecture. Accordingly, we argue that human difficulty with center-embedding structures is directly explained by the statistics of language use than by constraints on syntactic working memory.

\section*{Results}

Our goal was to test the predictions of the memory and statistical accounts via sentence production and sentence comprehension tasks completed by both LMs and human participants. 
Our production task asked participants to complete English sentences following preambles that committed them to a minimum center-embedding depth. For example, the preamble \textit{The manuscript which the student who} requires minimally (i) a relative clause after \textit{who} to modify \textit{the student}, (ii) a nested verb in the relative clause above to connect \textit{the student} and \textit{the manuscript}, and (iii) a verb phrase in the main clause that takes \textit{the manuscript} as its subject. Thus the required embedding depth is two. We ran an initial set of experiments focused on realistic (``shallow'') center-embedding depths based on hand-crafted materials (1 and 2 levels) and then progressed to our main test of very deep recursion (up to Depth 10) based on programmatically-generated materials. We evaluated the grammaticality and semantic plausibility of the completions using a binary score (Correct/Incorrect, evaluation details below).

Open-ended sentence completion is a challenging task because errors can manifest not only as a broken syntactic structure but also as implausible semantics or incorrect subject-verb agreement. We therefore complemented this production task with comprehension-oriented experiments that focused narrowly on subject-verb agreement as a proxy for syntactic parsing in humans and LMs, following prior work \parencite{Linzen2016-zr,hu_systematic_2020,lakretz2021can,Lakretz2022-sa,Lampinen2024-pm}. For example, the verb following \textit{The shore that the tide that the crab scuttles to} should be singular (e.g., \textit{reaches}) for its singular subject \textit{the tide}. 
This design allowed us to use participants' accuracy at selecting singular or plural forms of verbs at specific positions in the sentence to diagnose whether humans and LMs have incrementally recognized the syntactic structure of center-embedded sentences \parencite{Hu2023-wq}.

We evaluated 15 LMs in total and compared their performance with 463 human participants across tasks following maximally comparable experimental designs \parencite{Lampinen2024-pm}. The LMs included \textit{base} models (i.e., GPT 2 (4 sizes), Llama 2 (2 sizes), Llama 3 (2 sizes), OLMo, Mixtral) that are only pretrained to assign probabilities to upcoming words based on very large text datasets. Base LMs' behaviors are more straightforwardly attributable to their training statistics, but such models are also less ``steerable'' toward specific task goals \parencite{Ouyang2022-qh}. We therefore also included models that are post-trained (via e.g., reinforcement learning) for effective task following (i.e., Qwen 3.5 (9B), GPT OSS (20B), GPT 5, Gemma 3 (27B), Gemini 3 (flash preview)). Post-trained models' strengths and weaknesses for our goals are complementary to those of base models: post-trained LMs follow instructions more reliably, but their optimization objective is more opaque \parencite{Ouyang2022-qh}. We further distinguished open-weight and proprietary (closed-weight) post-trained models \parencite{Eiras2024-se}: open-weight models (GPT OSS, Gemma 3, Qwen 3.5) offer access to their token probabilities (a requirement for our comprehension task), whereas proprietary models (Gemini 3, GPT 5) tend to achieve better task performance \parencite{Manchanda2024-xf}. 

This range of model designs covers a spectrum of LM capacity, with implications for scientific inference: a conclusion that LMs exhibit superhuman center-embedding capacity from statistics alone would be most clearly supported by a weak base LM, whereas a conclusion that LMs are at or below parity with humans on center-embedding processing tasks would be most clearly supported by a strong post-trained LM. Thus, our design allows us to construct a conservative test of our conclusion, regardless of the direction of the outcome.

We also distinguished the ``online'' and ``offline'' mode of processing of center-embeddings. The offline mode refers to the scenario where LMs utilize ``inference time scaling''---e.g., generating ``thought tokens'' or calling external tools to solve the task despite masking the process from users \parencite{Nye2021-kp,Schick2023-wh,balachandran2025inference}---rather than doing strict greedy next-token decoding.
This offline setting is analogous to offering human experimental participants unbounded time and/or cognitive aids (e.g., pen and paper): they may perform better in such a setting, but that success might not bear on our question of interest.
Therefore, we restricted our LM evaluations to resemble greedy ``online'' next-token decoding as closely as possible.
This requirement prevented us from considering state-of-the-art agentic models as participants in our study (e.g., as of this writing, the GPT 6 Astra family of models), because these models natively use inference-time scaling and are thus of limited relevance to our scientific question.
We nonetheless evaluated leading models' ``offline'' performance (with reasoning enabled) in certain center-embedding tasks as an in-the-limit measure of LMs' grammatical competence.

Finally, to assess the causal contribution of language statistics to LMs' center-embedding capacities, we conducted simulations in which we directly finetuned a weak LM by current standards \parencite[GPT 2 (small);][]{Radford2019-bh} on center-embedded sentences (from Depth 1 to Depth 5) and evaluated the finetuned model on both production and comprehension tasks. 

\subsection*{Post-trained LMs with reasoning enabled can accurately analyze deeply center-embedded sentences}
We first evaluated the degree to which post-trained LMs can recognize errors in deeply center-embedded sentences, offline.
This evaluation served both a scientific purpose and a practical purpose.
Scientifically, this offline comprehension-based evaluation reveals LMs' competence in the limit for our key question: if LMs cannot distinguish correct from incorrect deep center-embeddings with reasoning enabled, they are unlikely to possess the core competence needed for our critical tests of incremental processing performance.
Practically, this evaluation allows us to test whether LMs can serve as reliable scoring models for our open-ended sentence completion task, which lacks a unique ground-truth correct answer.

\begin{figure}[htbp]
   \centering
   \includegraphics[width=0.85\linewidth]{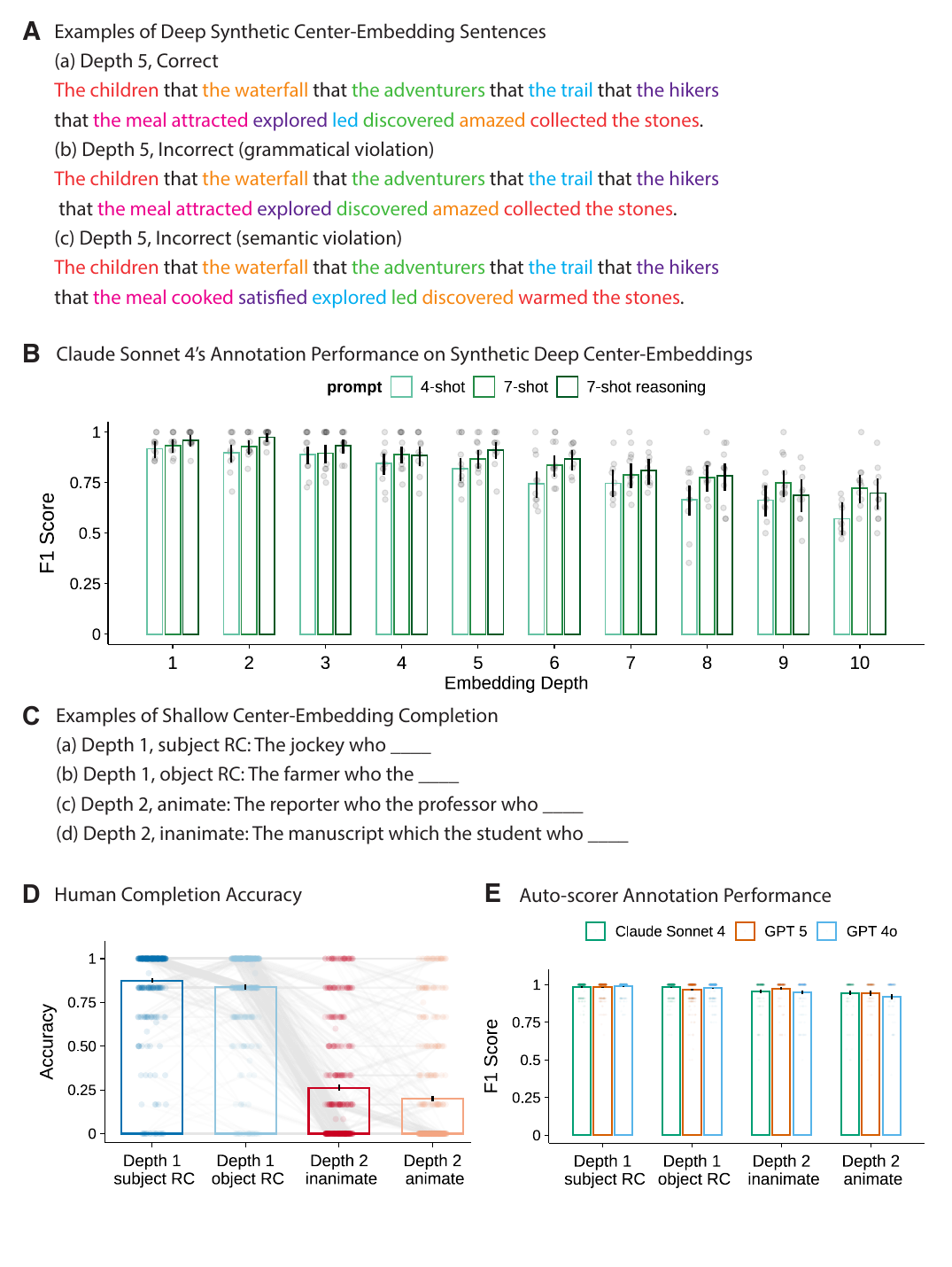}
    \caption{\textbf{A.} Synthetically generated deep embedding examples with five embedding depths (the same color marks the subject and its associated verb at the same depth); in (b), the verb \textit{led} that associates with \textit{the trail} is missing; in (c), the number of verbs is correct but their associated nouns violate the semantic selectional restriction of the verb. \textbf{B.} Claude Sonnet 4's annotation performance of synthetic deep center-embeddings under three prompts (jittered dots are F1 scores for 10 groups binned over 100 semantic topics; error bars are bootstrapped 95\% confidence interval (CI) with 2,000 samples). \textbf{C.} Example preambles for the shallow embedding completion task. \textbf{D.} Shallow embedding completion accuracy from human participants (n = 371) (jittered dots are per-participant mean accuracy; gray lines connect the same participant; error bars are bootstrapped 95\% CI). \textbf{E.} Three LMs' annotation performance on the human completed shallow embeddings (each dot is mean annotation F1 score per participant's completions; error bars are 95\% CI).}
    \label{fig:f2_hgse_annotation}
\end{figure}

To conduct our evaluation, we programmatically generated a synthetic dataset of 2,000 sentences covering center-embedding depths from one to ten across a balanced Correct/Incorrect split in three conditions: correct (n = 1,000), grammatical violation (n = 650), and semantic violation (n = 350) (see \textbf{Figure~\ref{fig:f2_hgse_annotation}A} for examples and \textbf{Methods} for details). 
We then prompted three post-trained proprietary LMs that were leading-edge at the time of the experiment (Claude Sonnet 4 and GPT 5, with GPT 4o as a non-reasoning baseline model) to score them against ground-truth labels using the F1 accuracy metric (\textbf{Eq. \ref{eq:f1}}).

We first focused on Claude Sonnet 4. To elicit its best possible performance, we added clear instructions in the prompt to steer its focus to the grammaticality and semantic plausibility of the sentence. We added four (and subsequently seven) center-embedding examples in order to facilitate few-shot learning \parencite{brown2020fewshot,Lampinen2024-pm}, as well as reasoning chains spelling out the rationale behind each binary judgment (see all prompts in \textbf{Table~\ref{tab:s_annotation_prompt}}). 
\textbf{Figure~\ref{fig:f2_hgse_annotation}B} shows the performance of Claude Sonnet 4 over ten depths of center-embeddings following three types of prompts. 
A mixed-effects logistic regression model showed that the performance slightly decreased as the embedding got deeper ($\beta$ = $-$0.16, $z$ = $-$8.06, $p$ = 7.4e$-$16) but adding just a couple more examples and reasoning chains could greatly improve the performance (average F1 = 0.86, $\beta$ = 0.92, $z$ = 3.83, $p$ = 0.0001) (see \textbf{Section~\ref{sec:s_annotation_result_synthetic}} for statistical analysis).

We then switched to GPT 5 and GPT 4o, using a small pilot study of 200 sentences for cost reasons.
The pilot sentences (a subset of the full set with varying embedding depths) revealed that while GPT 5 had near-ceiling F1 score (0.91, CI = [0.87, 0.95]), it required more than four times as many thought tokens (mean = 2,995, sd = 2,255) compared to Claude Sonnet 4 (mean = 640, sd = 165) (\textbf{Figure~\ref{fig:s_scorer_annotation}A}) and it had a 9.5\% chance of failing to produce a binary label at the first API call compared to 2.7\% in Claude Sonnet 4.
GPT 4o had the lowest F1 score (0.59, CI = [0.50, 0.67]) (see \textbf{Section~\ref{sec:s_annotation_result}} for detailed cross-LM comparison).

Overall, with reasoning enabled, post-trained LMs are reliably able to judge the correctness of center-embeddings that far exceed those that occur during ordinary language use, supporting both the existence of the critical competence of interest to our study and the use of LM judges for automated scoring of our production task---see also Refs. \parencite{gilardi2023chatgpt,bermejo2025llms}. Model performance comparison also indicates that future iterations of post-trained models that inherit and surpass current models' capacity should in theory have less trouble annotating deep center-embeddings (see \textbf{Section~\ref{sec:s_astrafable}} for updated sample analysis with more advanced LMs, e.g., GPT 6 Astra, Claude Fable 5.2, yielding consistent results in the main paper).

\subsection*{Humans struggle to produce shallow center-embeddings}

We then conducted an online production task, focusing first on the realistic (and relatively shallow) center-embeddings that have been the subject of prior work in humans \parencite{miller_free_1964,Gibson1999-es} and LMs \parencite{lakretz-etal-2022-transformers,Lampinen2024-pm}. We asked 371 native English speakers from Prolific (\url{https://www.prolific.com}) to type open-ended completions of 24 hand-crafted sentence preambles that committed them to producing center-embeddings up to depth two, varying the embedding depth (Depth 1 vs.\ Depth 2) and the animacy (animate vs.\ inanimate) of the main sentence subject (see \textbf{Figure~\ref{fig:f2_hgse_annotation}C}):

\begin{itemize}
\item \textbf{Depth 2 animate}: \textit{The reporter who the professor who \underline{\hspace{1cm}}}
\item \textbf{Depth 2 inanimate}: \textit{The manuscript which the student who \underline{\hspace{1cm}}}
\end{itemize}
As control conditions, we included preambles that only required a single (non-nested) relative clause (RC) in which either the grammatical subject or the grammatical object was extracted:
\begin{itemize}
\item \textbf{Depth 1 subject RC}: \textit{The jockey who \underline{\hspace{1cm}}}
\item \textbf{Depth 1 object RC}: \textit{The farmer who the \underline{\hspace{1cm}}}
\end{itemize}

The experiment produced 9,131 human sentence completions.
Expert annotators found that completions were syntactically correct and semantically plausible with high frequency in the Depth 1 conditions (85.6\%) and significantly lower frequency in the Depth 2 conditions (23.1\%, difference of 62.5\%) (\textbf{Figure~\ref{fig:f2_hgse_annotation}D}).
This outcome suggests that center-embedding indeed greatly increases human sentence production difficulty. Mixed-effects logistic regressions showed that within the Depth 2 conditions, preambles in the \textit{inanimate} condition (i.e., in which the subjects differed in animacy) elicited a higher completion accuracy than preambles in the \textit{animate} condition (in which the subjects were both animate; log-odds difference = 0.67, $z$ = 5.04, $p <$ 0.0001). Within the Depth 1 conditions, the subject RC condition elicited fewer errors than the object RC (log-odds difference = 0.52, $z$ = 3.63, $p$ = 0.0003). Both of these within-depth difficulty patterns are consistent with prior findings \parencite{gordon_memory_2001,Grodner2005-lh,Lau2021-xk}. See \textbf{Methods} and \textbf{Section~\ref{sec:s_human_shallow_generation}} for experimental design and analysis details.

We then tested three LM auto scorers from the preceding section (Claude Sonnet 4, as well as GPT 4o and 5) on annotating these human-generated shallow center-embeddings, evaluating each LM against consensus expert judgments as ground truth. \textbf{Figure~\ref{fig:f2_hgse_annotation}E} shows that all three scorers achieved near-ceiling F1 scores. Mixed-effects logistic regressions showed that none of the scorer outperformed the other two across all conditions, supporting that they achieved comparable performance on annotating shallow center-embeddings (see \textbf{Section~\ref{sec:s_score_human_shallow_completion}} for detailed statistical analysis). 

Aggregating the annotation results on both synthetic deep center-embeddings and human-generated shallow center-embeddings, Claude Sonnet 4 stood out as the best performing LM out of three candidates considering factors of capability, stability, and cost. It achieved near-ceiling alignment with the human annotators on shallow embeddings and impressive performance on detecting errors in very deep center-embeddings, at a lower reasoning cost than GPT 5. We therefore chose Claude Sonnet 4 as the scorer for our remaining human and LM completion tasks.

\subsection*{LMs show ambiguous results producing shallow center-embeddings}

We selected 10 pretrained LMs (of varying sizes from four families) and 5 post-trained LMs (from three families) as ``participants'' in the same sentence completion task performed by the human participants. 
We turned off the reasoning capacity of the post-trained LMs to ensure that we were evaluating online (incremental) processing. To ensure our design maximally induces LMs' capacity so that they align with the task goal, we explored prompting strategies and decoding temperatures.
For simplicity, here we report the best performing configuration (decoding temperature 0.1 using a story context), but results were qualitatively similar across configurations (see \textbf{Methods} and \textbf{Section~\ref{sec:s_shallow_generation}} for details and comprehensive results). A total of 5,616 completions were produced and scored by Claude Sonnet 4.

\begin{figure}[htbp]
    \centering
    \includegraphics[width=0.8\linewidth]{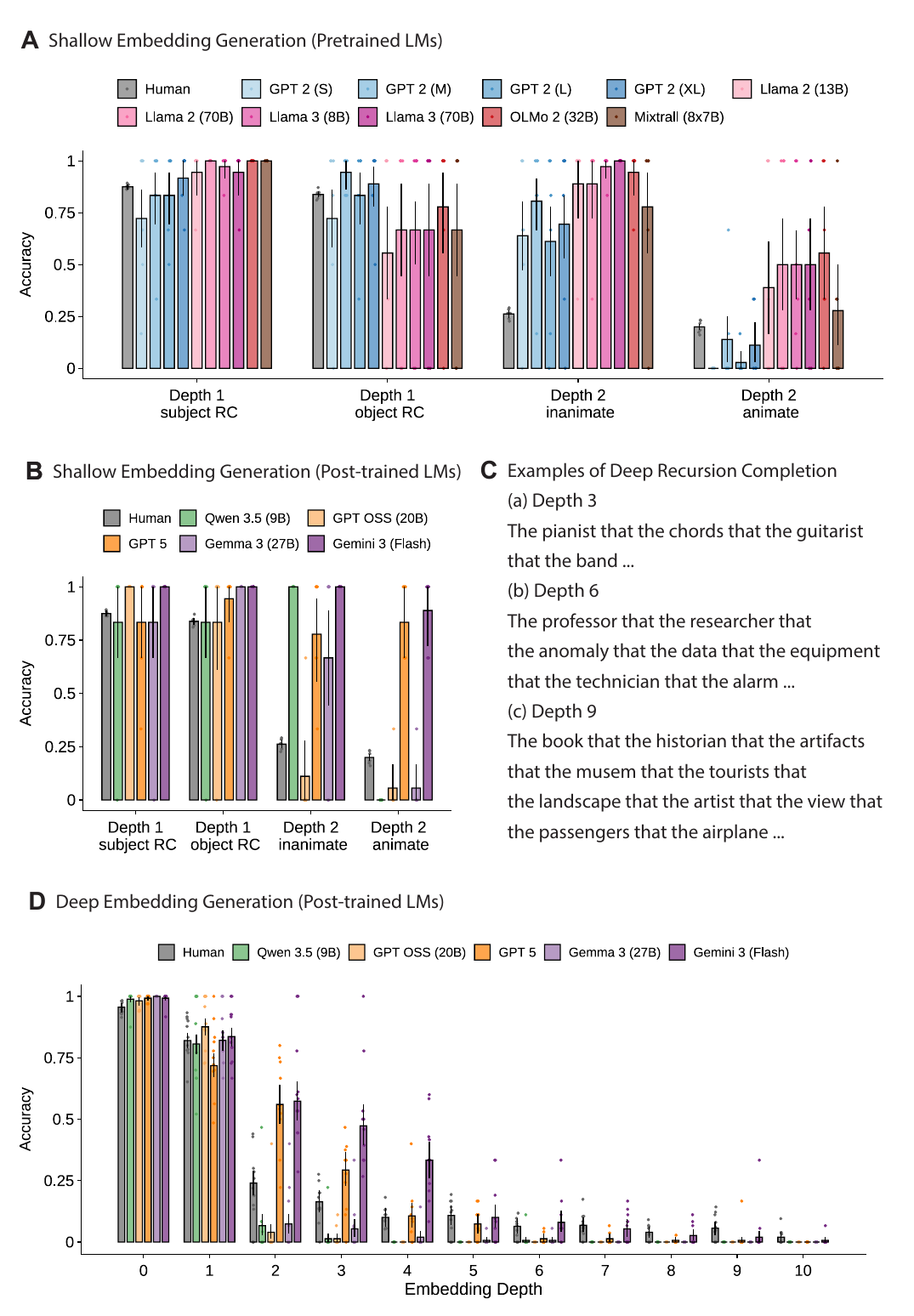}
    \caption{\textbf{A.} Shallow center-embedding completion accuracy for human participants (n = 371) and 10 pretrained LMs (best performing design variant: with story introduction instruction, at temperature 0.1). \textbf{B.} Shallow center-embedding completion accuracy for humans (n = 371) and  finetuned LMs (open-weight models at temperature 0.1). \textbf{C.} Example preambles for the deep center-embedding completion task. \textbf{D.} Deep center-embedding completion accuracy for human participants (n = 50) and finetuned LMs (with simple declarative prompt, open-weight models at temperature 0.1) (in A, B and D, bars represent mean accuracy per condition; error bars are 95\% bootstrapped confidence intervals; dots in A and B represent per-preamble accuracy; dots in D represent average accuracy per group of semantic theme out of 10 binned groups.)}
    \label{fig:f3_generation}
\end{figure}

\textbf{Figure~\ref{fig:f3_generation}A} compares humans and base LMs.
Results show that even though base LMs outperformed humans on average in both Depth 2 conditions (the animate condition: log-odds difference = 1.38, $z$ = 2.82, $p$ = 0.005; the inanimate condition: log-odds difference = 3.54, $z$ = 7.14, $p <$ 0.0001), they still showed substantial difficulty in the animate condition compared to the inanimate condition (log-odds difference = $-$2.82, $z$ = $-$10.61, $p < $ 0.0001), suggesting that they might not necessarily possess the capacity to generate well-formed center-embeddings (see \textbf{Figure~\ref{fig:s_pretrain_llm_shallow_generation}} for other setups showing similar human-like difficulty at Depth 2 conditions).

\textbf{Figure~\ref{fig:f3_generation}B} compares humans and post-trained LMs.
Results were mixed as a function of model: GPT-OSS showed a steep human-like drop in performance at Depth 2, Qwen 3.5 and Gemma 3 behaved similarly to the base models (super-human performance at Depth 2 inanimate, with a steep drop at Depth 2 animate), and GPT 5 and Gemini 3 showed strong performance across all four conditions, greatly surpassing humans in the Depth 2 conditions.
Statistically, in the Depth 2 inanimate condition, humans underperformed both open-weight and proprietary post-trained models (human vs. open LMs, log-odds difference = $-$1.41, $z$ = $-$5.02, $p <$ 0.0001; human vs. proprietary LMs, log-odds difference = $-$3.12, $z$ = $-$5.84, $p < $ 0.0001). In the Depth 2 animate condition, humans underperformed the proprietary finetuned models but marginally outperformed the open-weight finetuned models (human vs. open LMs, log-odds difference = 1.87, $z$ = 2.58, $p$ = 0.027; human vs. proprietary LMs, log-odds difference = $-$3.22, $z$ = $-$6.62, $p < $ 0.0001) (see \textbf{Figure~\ref{fig:s_llm_shallow_gen}} for other setups showing similar results).

Overall, although both pretrained and post-trained LMs quantitatively surpassed humans in the Depth 2 inanimate condition (except for GPT OSS), most of them exhibited substantial difficulty in the harder Depth 2 condition when the two adjacent subjects shared the animacy feature.
The main exceptions were the two proprietary LMs (GPT 5, Gemini 3), which showed near-ceiling performance across conditions.
Does this outcome mean that GPT 5, Gemini, and other high-performing models have acquired generalized center-embedding abilities, in line with the predictions of the memory account?
Not necessarily: the models have orders of magnitude more exposure to language than humans, and thus relatively greater statistical experience with Depth 2 center-embedding constructions, which do occur (albeit rarely) in ordinary language use \parencite{karlsson2007constraints,Schuler2010-fs}.
These differences in statistical experience could potentially explain certain models' performance gains at Depth 2 \parencite{christiansen1999toward}. Yet in order to truly distinguish the predictions of our hypotheses of interest, we needed to push the models beyond the range of ecologically plausible embedding depths.

\subsection*{LMs and humans have similar difficulties producing very deep center-embeddings}

For our main experiment, we probed models' (and humans') completion performance on very deeply center-embedded sentences.
A new cohort of human participants from Prolific (n = 50) and the same set of post-trained LMs completed preambles from Depth 1 to Depth 10 (from the easiest to the hardest in a curriculum-learning manner). 
Base models were excluded due to their difficulty with instruction-following even in our simpler shallow-embedding task.
The preambles in this experiment were programmatically created from materials in the auto scorer evaluation task (see \textbf{Figure~\ref{fig:f3_generation}C} for examples). 
As above, we varied the LMs' prompt design and temperature settings, and report the best-performing configuration here for simplicity (open-weight models with 0.1 decoding temperature under a simple declarative instruction; see \textbf{Section~\ref{sec:s_deep_generation}} for comprehensive results).
Across both humans and LMs, the experiment generated a total of 42,250 completions, which were scored by Claude Sonnet 4.

\textbf{Figure~\ref{fig:f3_generation}D} compares humans and post-trained LMs.
Mixed-effect logistic regressions showed that humans and both open-weight and proprietary LM groups performed similarly at Depths 0 and 1 (human vs. proprietary LMs: log-odds difference = 0.58, $z$ = 0.91, $p$ = 0.634; human vs. open-weight LMs: log-odds difference = 0.76, $z$ = 1.53, $p$ = 0.277), as expected based on the preceding experiment. Proprietary (but not open-weight) LMs outperformed humans at Depths 2 to 4 (human vs. proprietary LMs: log-odds difference = $-$1.84, $z$ = $-$2.90, $p$ = 0.010; human vs. open-weight LMs: log-odds difference = 1.88, $z$ = 3.69, $p$ = 0.0007) but converged to a human-like (and poor) performance pattern from Depth 5 on (for Depths 5 to 7, human vs. proprietary LMs: log-odds difference = $-$0.58, $z$ = $-$0.88, $p$ = 0.656, human vs. open-weight LMs: log-odds difference = 3.18, $z$ = 4.03, $p$ = 0.0002; for Depths 8 to 10, human vs. proprietary LMs: log-odds difference = 0.01, $z$ = 0.02, $p$ = 0.999, human vs. open-weight LMs: log-odds difference = 9.41, $z$ = 0.39, $p$ = 0.922).

We further found that enabling reasoning in the proprietary models unlocked dramatic improvements in deep center-embedding production performance across depths (\textbf{Figures~\ref{fig:s_flm_human_deep_generation_thinking}, ~\ref{fig:s_astrafablecs4}B}).
This result converges with our earlier finding: reasoning models both score and generate deep center-embeddings accurately.
This provides strong evidence that the models possess the core linguistic competence needed in order to test our hypothesis of interest, and that the difficulties they experience in our experiments reflect processing difficulties, not general grammatical competence.

What should we make of the fact that certain LMs show a transient advantage over humans at intermediary depths (2-4)?
This result on its own is ambiguous.
One possibility is that this difference reflects a small effect of working memory in humans, in line with the predictions of the memory account.
But it might also reflect the LMs' greater statistical exposure to language relative to humans (as discussed above), or their capacity for perfect recall of arbitrarily distant words to condition their probabilistic expectations.
We return to this point in the \textbf{Discussion}, while emphasizing here that neither possibility fundamentally undermines our core claim: our results clearly do not support the sea change in center-embedding performance predicted by the memory account, but instead show a qualitatively human-like race to floor performance as a function of depth, albeit with a slightly shallower rate of degradation for some models relative to humans (\textbf{Figure~\ref{fig:theory_prediction}}).

\subsection*{LMs and humans struggle similarly to parse center-embedded sentences}

\begin{figure}[htbp]
    \centering
    \includegraphics[width=0.65\linewidth]{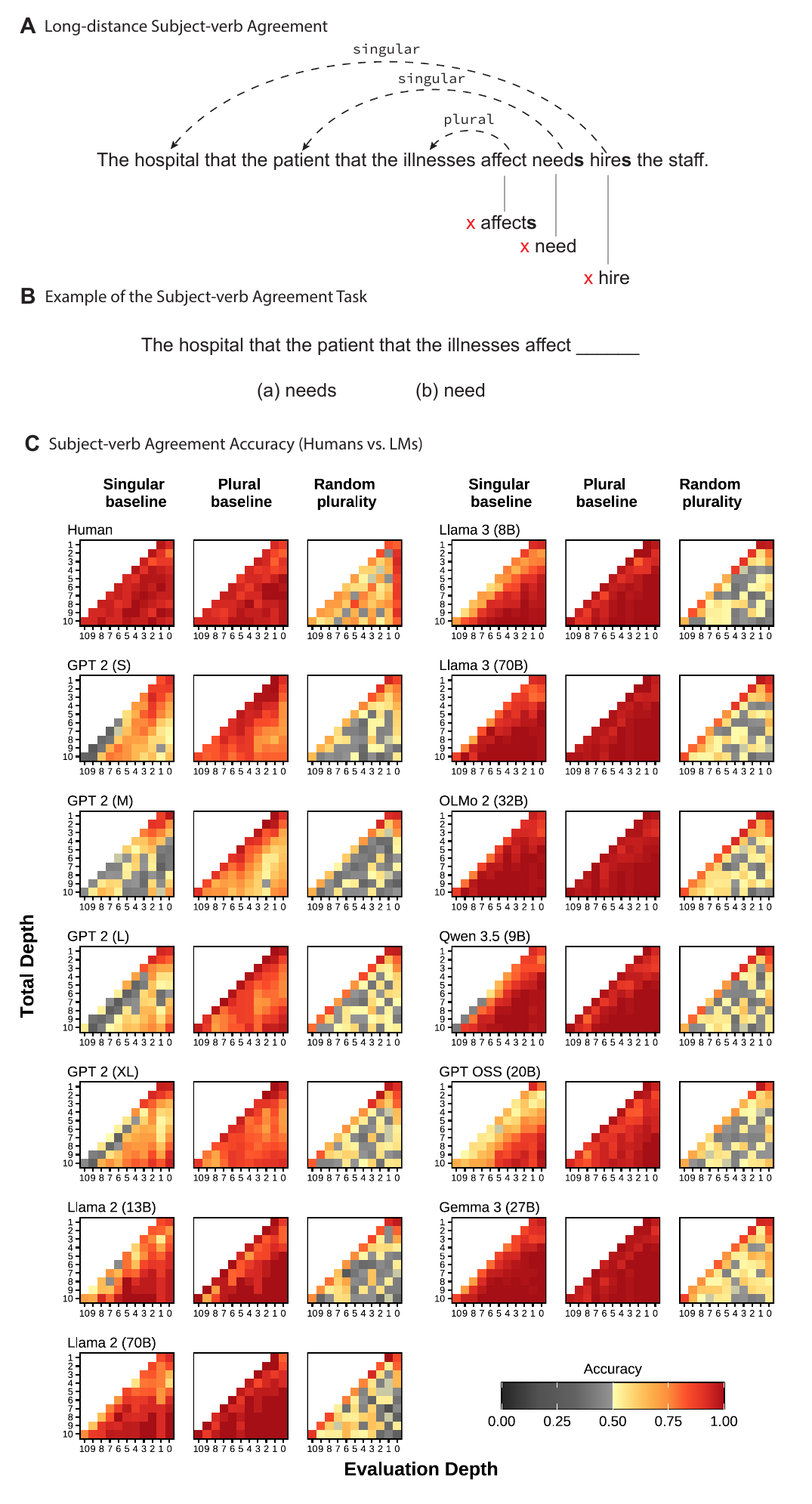}
    \caption{\textbf{A.} A Depth-2 center-embedding example: three verbs each depend on their corresponding subject (indicated by arrows) for number agreement. \textbf{B.} An example trial for human participants. \textbf{C.} Accuracy map for the subject-verb agreement task for humans (n = 42) and LMs across total embedding depth, evaluation depth, and preamble condition. The $y$ axis numerically represents the minimal center-embedding depth required by the preamble. The $x$ axis is the evaluation depth for verb agreement, from the innermost, deepest depth (10) to the outermost depth (0, the main verb). Preamble patterns refer to the singular vs. plural forms of the NPs in the preamble. The NPs in baseline conditions had the same number feature (singular or plural) across all NPs of the sentence. The NPs in random plurality condition had randomly assigned plurality within the same sentence.}
    \label{fig:f4_implicit_agreement_surprisal}
\end{figure}

Our experiments thus far have focused on sentence completion tasks to evaluate human and model center-embedding abilities. But completions can fail in ways that do not necessarily bear on mastery of the syntactic structure of center-embeddings. For example, our evaluations require that the verbs in the completion are semantically plausible with their subjects. For \textit{The waiter that the customer that the menu attracted ...}, a semantically coherent verb should be \textit{tipped} instead of \textit{served} because the latter would describe an implausible event (\textit{the customer served the waiter}) against world knowledge.
Such implausible continuations could arise from an error in the LM's representation of the hierarchical structure of the sentence, but they could also arise if the LM correctly represented the number and type of subject-verb dependencies \parencite{Yao2021-oy,Zhang2024-lm}, but nonetheless selected a verb that does not align with human common sense.
To address this concern, we ran a complementary set of experiments focused on sentence \textit{comprehension} or \textit{parsing}, rather than production, using the widely-used subject-verb agreement task \parencite{Linzen2016-zr,hu_systematic_2020} as a proxy (\textbf{Figure~\ref{fig:f4_implicit_agreement_surprisal}A}) for LMs' and humans' incremental parse states. If participants reliably track the hierarchical dependencies between the subjects of nested relative clauses and their (often distant verbs) by assigning them correct agreement inflection across embedding depths, we infer that they are doing so via correct implicit representations of center-embedding structures (see \textbf{Methods} for task details). 

We generated 19,500 test items using the same template as in \textbf{Figure~\ref{fig:f2_hgse_annotation}A} and varied the total depth of center-embeddings (Depth 1 to 10), the evaluation position ($n+1$ positions for Depth $n$), the semantic theme ($t = 100$), and the noun phrase (NP) sequence condition (singular baseline: all noun phrases in the preamble were singular, plural baseline: all noun phrases were plural, random plurality: each noun phrase had a 50\% chance of being singular or plural). 
The baseline conditions have trivial solutions which would be to use the same form---singular or plural---as the prefix to finish the sentences.
The critical condition was therefore the random plurality condition, since only in this condition does syntactic structure need to be tracked in order to produce the correct answer.

We tested a new cohort of human participants from Prolific (n = 42) and all but one of our open-weight LMs (we excluded Mixtual for tokenizer-related reasons; see \textbf{Methods}). We did not include proprietary models because they do not expose their token probabilities, as required for our evaluation.
The task for human participants was a binary forced-choice: they were given a list of 195 test sequences (a subset from the total samples) which stopped at a random evaluation depth; they were then asked to choose the most likely continuation out of two options that only differed in number feature. 
For example, the sentence in \textbf{Figure~\ref{fig:f4_implicit_agreement_surprisal}B} would correspond to a trial where participants would see the sequence up to \textit{affect} and be asked to select the upcoming word from \textit{needs} and \textit{need}.  
For the LM experiment, we passed the preamble before the evaluation position as context and compared the probabilities assigned by the model to the singular vs.\ plural forms of the critical verb of evaluation. An LM with intact deep hierarchical knowledge should assign higher probability to the grammatical continuation that adheres to the long-distance number agreement. 
For example, in \textbf{Figure~\ref{fig:f4_implicit_agreement_surprisal}A}, \textit{needs} should have higher probability than \textit{need}.
These relative probabilities were converted to a binary accuracy score (whether the correct continuation was assigned higher probability) in order to enable apples-to-apples comparisons between humans and LMs.

\textbf{Figure~\ref{fig:f4_implicit_agreement_surprisal}C} shows that the two baseline conditions generally produced higher accuracy than the critical random plurality condition for both humans and LMs, as expected. The singular condition was generally harder than the plural condition. In the random plurality condition, human participants had an above-chance accuracy at most positions across embedding depths (56 out of 65 positions were above chance; mean accuracy across all positions = 0.67, $\pm$0.13). Most LMs performed below chance for most intermediate depths, especially when the total depth exceeded three (the average number of evaluation positions below chance across LMs was 23 out of 65). Out of the 12 LMs, Gemma 3 performed the best but still fell short of humans in the random plurality condition (mean accuracy for Gemma 3: 0.59 ($\pm$0.01), mean accuracy for humans: 0.67 ($\pm$0.13), with a statistically significant difference under logistic regression: $\beta$ = $-$0.29, $z$ = $-$5.86, $p <$ 4.64e$-$09). Adding eight shallow embedding examples before each preamble increased LMs' performance via few-shot learning \parencite{Lampinen2024-pm} (\textbf{Figure~\ref{fig:s_agreement_8shot}}), but the sharp drop in accuracy rates at intermediate depths persisted, with the best-performing LMs statistically indistinguishable from humans under logistic regression (Gemma 3: $\beta$ = 0.03, $z$ = 0.51, $p$ = 0.61; Llama 3 (70B): $\beta$ = 0.09, $z$ = 1.71, $p =$ 0.09) (see \textbf{Section~\ref{sec:s_implicit_verb_stats} for detailed analysis}).

Some items in the random plurality condition are solvable with simple syntax-free heuristics. In particular, when evaluation depth is 0 (right column of the subplots), the task can be solved by an ``agree-first'' rule (agree with the first noun in the sentence), and when evaluation depth equals total depth (diagonal of the subplots), the task can be solved by an ``agree-last'' rule (agree with the most recent noun in the sentence).
Both humans and LMs seem to be attracted to these heuristic solutions, but in different degrees.
Humans show strong performance in the final column and weak performance along the diagonal, suggesting that they may be considering an agree-first rule more strongly than an agree-last rule.
LMs show the opposite pattern: strong performance along the diagonal and weak performance in the final column, suggesting that they may be considering an agree-last rule more strongly than an agree-first rule.
The two rules are of course contradictory in most conditions and therefore cannot be used simultaneously, so it is unsurprising that participants tend to gravitate toward one or the other.
But this systematic divergence in preference between humans and LMs was unanticipated by our prior theoretical hypotheses, and we leave it for future investigation.

In summary, our parsing experiments provided no evidence that LMs exhibit the super-human center-embedding capacity predicted by the memory account.

\subsection*{Even weak LMs can reliably process deep center-embeddings when finetuned to do so}

Our evaluations so far have concentrated on existing LM artifacts trained primarily on the statistics of real language, and our results have largely aligned with the empirical predictions of the statistical account, rather than the memory account.
However, the statistical account makes a further prediction: if LMs were trained on different language statistics in which center-embeddings occurred frequently, then they should come to exceed humans in their capacity to process center-embeddings \parencite{christiansen1999toward}.
Here we tested this prediction \textit{in silico}.

We finetuned GPT-2 (small)---the ``weakest'' model in our LM cohort---on 10,000 synthetically generated center-embeddings with a uniform distribution of total embedding depth from one to five, using a standard next-token prediction objective. All the verbs were in present tense and agreed in number with their subjects (e.g., Depth 3: \textit{The corals that the water that the tanks that the creatures inhabit contain sustains shelter the eels.}). We selected finetuning hyperparameters (batch size, learning rate, etc.) in an independent development set and then tested the model on the same agreement task completed by our human and LM participants in the previous experiment. See \textbf{Methods} and \textbf{Section~\ref{sec:s_finetune_gpt2_big_section}} for the detailed finetuning procedure.

\begin{figure}[htbp]
    \centering
    \includegraphics[width=0.6\linewidth]{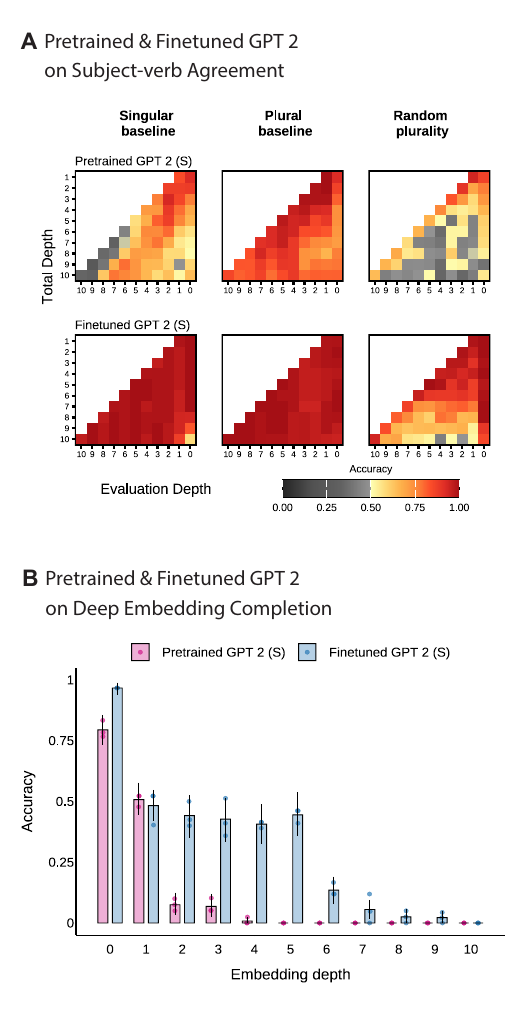}
    \caption{\textbf{A.} Accuracies for pretrained and finetuned GPT 2 (small) on our subject-verb agreement task. The $y$ axis numerically represents the minimal number of center-embeddings required by the number of noun phrases (NPs) in the preamble minus one. The $x$ axis is the evaluation depth where the highest number indicates the innestmost depth and the lowest number 0 refers to the main verb. \textbf{B.} Accuracies for pretrained and finetuned GPT 2 (Small) on completing deep embedding sentences (same task as in Figure~\ref{fig:f3_generation}D). Both GPT 2 models were set to temperature 0.1 (see temperature 1.0 result in Figure~\ref{fig:s_finetune_gpt2_deep_generation_twotemp}). Completions were evaluated by Claude Sonnet 4.}
    \label{fig:f5_finetuning_gpt2}
\end{figure}

\textbf{Figure~\ref{fig:f5_finetuning_gpt2}A} shows a substantial increase in accuracy for the finetuned GPT 2 model across all three preamble conditions, including through Depth 5 (the maximum finetuned depth) in the key random plurality condition (compared to baseline GPT 2 performance, singular baseline: log-odds difference = 3.18, $z$ = 22.46, $p <$ 0.0001, plural baseline: log-odds difference = 1.77, $z$ = 12.67, $p <$ 0.0001, random plurality: log-odds difference = 1.59, $z$ = 23.99, $p < $0.0001). The average accuracy rate in all evaluation positions rose from 0.49 (CI = [0.47, 0.52]) in the pretrained model to 0.73 (CI = [0.69, 0.78]) in the finetuned model (49\% increase).
Importantly, the model only showed some limited capacity to generalize this improvement to untrained depths (Depths 6-7). 
This outcome is consistent with the interpretation offered above that some LMs may outperform humans in Depths 2-4 thanks primarily to greater statistical exposure to rare constructions in English, rather than to their greater WM capacities.

We then extended this evaluation to the deep embedding completion task (\textbf{Figure~\ref{fig:f3_generation}D}). None of the tested preambles appeared in the finetuning data. \textbf{Figure~\ref{fig:f5_finetuning_gpt2}B} shows the completion accuracy evaluated by Claude Sonnet 4 across embedding depths. The finetuned model shows a sharp improvement of its generation capacity up to Depth 5, the maximal depth in the finetuning dataset. In line with the results from the agreement experiment, the finetuning gain weakly generalizes to an untrained depth (Depth 6). Mixed-effects logistic regressions showed that the finetuned model had an increased advantage from the pretrained model as embedding depth increased ($\beta$ = 1.06, $z$ = 8.76, $p <$ 2e$-$16; see \textbf{Section~\ref{sec:s_finetune_result}} for detailed statistical results). Overall, our results on finetuning and evaluating GPT-2-based models across comprehension and production tasks show that the statistical structure of language causally mediates the model's center-embedding capacity in ways that align with the predictions of the statistical account: performance is best for constructions that are well-attested in the model's experience, with some limited generalization to novel depths only within a narrow range.

\section*{Discussion}

In this study, we revisited a decades-old question at the core of linguistics and cognitive science: what does human difficulty with linguistic recursion (\textbf{Figure~\ref{fig:example}B}) reveal about the structure of language and language processing in the mind \parencite{Chomsky1957-qd,Chomsky1965-us,Hauser2002-im,Fitch2005-va,Soschen2008-kl,Watumull2012-rq,Berwick2013-of,Watumull2014-pp,Bolhuis2014-tj}? We tested two competing accounts: the memory account explains human center-embedding difficulty as a consequence of limitations in the human working memory (WM) system \parencite{miller1963finitary,bever1970cognitive,Kimball1973-jd,Frazier1985-gf,Abney1991-jr,Resnik1992-ca,Gibson1991-ld,Gibson1999-es,Gibson2000-pp,Lewis2005-bz,van-Schijndel2013-ze,Rasmussen2018-tq}, whereas the statistical account explains human center-embedding difficulty in terms of the frequency of exposure to center-embedded constructions\parencite{christiansen1992non,christiansen1999toward,Christiansen2001-qf,christiansen2009usage,Engelmann2009-rd,Vasishth2010-et,Frank2016-pf,Futrell2017-gr}. These two accounts make opposite predictions about what would happen if human WM capacity constraints were relaxed: the memory account predicts that such an intervention would unlock much greater capacity for processing center-embedded sentences, whereas the statistical account predicts that center-embedding difficulty would be essentially unchanged (\textbf{Figure~\ref{fig:theory_prediction}}).
We argued that current Transformer language models (LMs) are an appropriate instrument for testing these counterfactual predictions that are difficult to test in humans: available evidence indicates that such LMs achieve human-like language mastery without human-like WM constraints, and we therefore tested the predictions of our hypotheses of interest using LMs as a model system, relative to humans.

Our investigation revealed a high degree of behavioral similarity in center-embedding processing between humans and LMs across model designs and evaluations, as predicted by the statistical account but not the memory account.
In particular, we showed that even large-scale post-trained models struggled to produce and parse very deep center-embeddings (up to Depth 10), and that LMs' performance degraded as a function of embedding depth in a qualitatively similar way to the performance of our human participants in the same set of tasks.
We further showed through simulations that statistical exposure causally mediated LMs' center-embedding performance in the way predicted by the statistical account: finetuning even a small-scale LM (GPT-2 small) on deep center-embeddings led to dramatic improvements in center-embedding processing that generalized only slightly beyond the trained depth, in line with similar (albeit more modest) training effects on center-embedding processing that have been previously reported in humans \parencite{Wells2009-wt}.
Together, these results demonstrate both (a) that the statistics of language are sufficient to produce human-like center-embedding difficulty without human-like WM constraints (consistent with the statistical account), and (b) that comparatively weak WM constraints in a system with otherwise human-like behavioral mastery of grammar (LMs) are not sufficient to produce substantial improvements in center-embedding processing (contrary to the memory account).

To head off plausible misinterpretations of these claims, we emphasize the following points of clarification.
\textit{First}, we are not saying that humans have no WM capacity constraints.
Our study takes for granted the abundant prior evidence of human WM capacity constraints, both in general \parencite{cowan2001magical,engle2002working,baddeley2012working} and in sentence processing specifically \parencite{Just1992-du,gibson_linguistic_1998,mcelree_memory_2003,Lewis2006-hb}.
\textit{Second}, we are not denying the relevance of WM capacity constraints to human sentence processing.
To the contrary, members of our team have directly argued in prior work for an influence of WM retrieval difficulty on related sentence processing effects in human behavioral and brain data \parencite{gibson1999memory,Gibson2000-pp,grodner_consequences_2005,Shain2016-pc,shain_robust_2022}.
\textit{Third}, we are not denying that human linguistic representations are recursive or hierarchical.
Our results are largely neutral with respect to this question.
For example, the statistical effects that we observe could arise from a purely sequential probabilistic processor \parencite{Frank2011-zc}, from a symbolic recursive probabilistic processor \parencite{Van_Schijndel2013-te}, or from some hybrid of the two.
In contrast to each of these possible misinterpretations, our argument is simply that WM capacity constraints are neither necessary nor sufficient to explain an intensively-studied behavioral effect in humans that is widely attributed to these constraints (center-embedding processing difficulty), and that the effect is better explained on statistical grounds irrespective of any WM mechanisms involved in representing and processing syntactic structure.
Despite these clarifications, proponents of the memory account have several substantive objections available, which we address below.

\paragraph{Objection 1: The LM-human performance gap in depths 2-4 are driven by human WM constraints.}

The memory account is one possible explanation for our finding that humans underperform proprietary post-trained LMs in a narrow window of depths beyond those typically attested in natural language (Depths 2-4, \textbf{Figure~\ref{fig:f3_generation}D}): such a gap would arise if humans (but not LMs) were subject to WM constraints that increased the relative difficulty experienced in these conditions.
While we acknowledge this possibility, two facts weaken its relevance to our core claims.
\textit{First}, the statistical account also offers a natural explanation of this transient performance difference: LMs may outperform humans in a narrow window of depths because they have orders of magnitude more exposure to language than any human \parencite{warstadt2022artificial,Frank2023-zr} and thus orders of magnitude more opportunity to encounter rare constructions like multiple center-embeddings.
This greater exposure may mean that LMs have a better statistical model of ``long-tail'' linguistic structures than humans do, which may in turn allow them to generalize slightly further in depth (based on those statistics) than humans can.
Our simulation results directly support the possibility of statistical generalization to a narrow range of novel depths: LMs finetuned on center-embeddings up to Depth 5 show modest performance benefits to untrained Depths 6 and 7, but little beyond that (\textbf{Figure~\ref{fig:f5_finetuning_gpt2}}).
\textit{Second}, even if this transient LM-human performance difference is driven by uniquely human WM capacity constraints, the effect is too small to support WM as the primary driver of human center-embedding difficulty \parencite{miller1963finitary}, and the LMs' performance remains far below the qualitative predictions of the memory account (\textbf{Figure~\ref{fig:theory_prediction}}), according to which arbitrary depths should impose little processing difficulty until the capacity limit is reached.
Instead, we find that even the strongest LM in our sample is already around 50\% accuracy by Depth 2, dropping to around 30\% accuracy by Depth 4 (\textbf{Figure~\ref{fig:f3_generation}D}).
The LM in other words is still more likely than not to produce a bad continuation in these conditions, despite the fact that the human likelihood of producing a bad continuation is quantitatively higher.
The impression given by our results is not that the LMs have removed the key processing impediment facing humans (WM, under the memory account), but rather that humans and LMs experience a similar degradation toward floor performance as a function of depth, with humans and LMs differing only in the quantitative rate of that degradation (consistent with the statistical account).
Whether WM capacity constraints in humans are responsible for the transient performance gap that we observe in Depths 2-4 cannot be resolved on the basis of our study, and we leave this question to future investigation.

\paragraph{Objection 2: LMs do not process language in the same way that humans do.}

The degree of process-level alignment between humans and Transformer LMs is an active area of ongoing research \parencite{Geiger2023-ik,tuckute2024language} that has produced claims of both convergence \parencite{Schrimpf2021-zi,Caucheteux2022-rg,ryu2025memory} and divergence \parencite{Oh2023-vw,Timkey2023-qb,Huang2024-dz}.
Skeptics of our claims may object that our LM evaluations have little bearing on human center-embedding processing because LM language processing may rely on substantively different mechanisms from those used by human minds.
However, our claims do not assume process-level alignment between humans and LMs.
We only assume that the LMs we analyzed have the grammatical competence and WM capacity (see response to \textbf{Objection 3}) required to make them appropriate tests of the causal relationships between WM capacity, linguistic usage, and center-embedding difficulty.
It is of course possible that LMs and humans show similar patterns of center-embedding difficulty through qualitatively different mechanisms, but then center-embedding difficulty cannot be treated as evidence of a WM-based mechanism (because LMs show the same pattern).

\paragraph{Objection 3: LMs do not have the competences required to be appropriate model systems for this question.}

Our claims rely on two key assumptions: (a) that LMs achieve a qualitatively human-like mastery of linguistic structure and (b) that LMs have the WM capacity required to learn deeply recursive functions.
If either assumption is false, then LMs would not be eligible to test the memory account's prediction.
But both of these assumptions are strongly supported by the empirical record from this and other studies.
Regarding LM mastery of linguistic structure, current LMs rarely make grammatical errors and systematically pass as human \parencite{Jones2026-bh}, and they show robust sensitivity to grammatical structure in focused tests \parencite{Gauthier2020-bi,hu_systematic_2020,Hu2024-yl,Rozner2025-pp,Boguraev2025-zj}, including in English nested relative clause constructions \parencite{lampinen_can_2023}.
In our own evaluations, we found that post-trained LMs can accurately produce and judge the grammaticality of very deeply nested center-embedded sentences with thinking mode enabled (\textbf{Figures~\ref{fig:f2_hgse_annotation}B}, \textbf{~\ref{fig:s_scorer_annotation}}, \textbf{~\ref{fig:s_astrafablecs4}A}, \textbf{~\ref{fig:s_astrafablecs4}B}).
Together, these results make it unlikely that LMs have simply failed to acquire the relevant linguistic competences.
Regarding LM working memory capacity, the Transformer LMs under consideration in this study retain verbatim memory of thousands of words of context \parencite{Dao2022-ne,Yang2024-iz,Lu2025-nc}, exceed human performance in WM tasks \parencite{delangis2026strongmemory,schug2026wm,Wang2026-yb}, and can approximate recursive functions beyond the range of human plausibility \parencite{Yao2021-oy,Zhang2024-lm,Murty2023-fy}.
In our own evaluations, we found that even a comparatively weak LM (GPT-2 small) could be directly finetuned to process center-embedding depths well beyond those mastered by humans.
Thus, although we acknowledge the importance of these assumptions to our arguments, we believe both assumptions are well supported by the evidence.

\paragraph{Objection 4: Human WM constraints shaped the statistics of language on an evolutionary timescale.}

LMs model the \textit{synchronic} statistics of language as it exists today, but those statistics may themselves have been shaped \textit{diachronically} over evolutionary time by the WM constraints of the humans who produced them, because those humans would only be able to reliably produce sentences that they could successfully plan and utter without catastrophic memory failure.
In such a situation, human WM capacity constraints would serve as a filter on possible patterns of language use, and those constraints would then be reflected in the statistics of the languages that survive this evolutionary pressure.
We recognize that it is of course possible that WM shaped language statistics over evolutionary time in ways that cause statistical learners to exhibit human-like center-embedding difficulty without human-like memory constraints.
But this line of argument still concedes our point: the resulting statistics are sufficient on their own to explain center-embedding difficulty (as it exists in contemporary English speakers) as purely an effect of learning.
This evolutionary objection abandons the standard view in psycholinguistics that center-embedding difficulty directly reflects constraints on the memory systems that support incremental, real-time sentence understanding \parencite{miller_free_1964,Hawkins1994-pv,Gibson2000-pp}.

\paragraph{Objection 5: The results are compatible with the memory account.}

The memory and statistical accounts are logically compatible: humans may represent center-embeddings recursively in a capacity-constrained WM store while still being influenced by the same statistical regularities that shape behavior in LMs.
We do not dispute this.
Nevertheless, our results weaken the memory account as an \textit{explanation} of the behavioral facts that motivate it, at least in the case of center-embedding constructions (one of the clearest cases of recursive linguistic nesting), for two reasons.
The \textit{first reason} is Occam's razor: there is independent reason to believe that human sentence processing is exquisitely sensitive to the statistics of natural language \parencite{Jurafsky1996-tu,Hale2001-da,Pollatsek2006-di,Norris2006-wb,Levy2008-nj,Wilcox2023-bq,Shain0-xn}, so statistical machinery is needed in theoretical models of sentence comprehension regardless of any assumptions about the memory system.
Our results show that the statistical structure of language is largely sufficient to produce human-like incremental center-embedding difficulty on its own, weakening the empirical motivation for positing specific WM architectures that do little additional explanatory work.
The \textit{second reason} is the memory account's failed prediction: greater WM capacity in an otherwise competent language user does \textit{not} lead on its own to qualitatively greater mastery of center-embedding processing.
The memory account leaves this outcome unaccounted for, and it is thus neither necessary nor sufficient to explain the empirical data.
Our results thus do not contradict the cognitive hypotheses underlying the memory account, but they weaken the evidence for those hypotheses.

In light of these arguments, we conclude from our study that the empirically best-supported view of human incremental center-embedding difficulty is that it is simply a statistical effect \parencite{Hale2001-da,Levy2008-pk}: deeply nested center-embeddings are rare and therefore unexpected, making them difficult to produce and comprehend.

\section*{Methods}

\subsection*{Human participants}

We recruited native English speakers from \url{Prolific.com} to finish our sentence completion and comprehension tasks. All participants provided informed written consent to participate in the study, which was approved by the Institutional Review Boards of Massachusetts Institute of Technology (Committee on the Use of Humans as Experimental Subjects) and Stanford University (Stanford Institutional Review Board Office). Participants were paid based on an hourly rate of at least \$12. We only analyzed the data from participants who passed attention check/quality control questions in the task and self-reported as native English speakers.

\subsection*{Language models}

\textbf{Auto scorers.} Three post-trained models were evaluated as auto scorers: GPT 4o (as of 2025-08), GPT 5 (as of 2025-08-07) and Claude Sonnet 4 (as of 2025-05-14). Although the precise training mix for these models is proprietary and unknown, all three models are known to have been optimized for next-token prediction on a mixture of content, including web text, formal reasoning, and code. GPT 5 and Claude Sonnet 4 natively use ``reasoning'' (thought tokens) at inference time \parencite{wei2022chain}. We set their reasoning effort as standard. We did not include Gemini 3 as a potential scorer because it had not been released at the time of the experiment. At the time of submission, we ran additional evaluations on frontier models GPT 6 Astra and Claude Fable 5.2 and confirmed that critical results in deep center-embedding generation remained consistent across scorers (see \textbf{Section~\ref{sec:s_astrafable}}). 

\textbf{Pretrained LMs as participant models.} We ran ten pretrained base language models as ``participants'' in our completion and comprehension tasks. They were GPT 2 (small), GPT 2 (medium), GPT 2 (large), GPT 2 (XL), Llama 2 (13B), Llama 2 (70B), Llama 3 (8B), Llama 3 (70B), OLMo 2 (32B), and Mixtral (8x7B). We queried them through the Huggingface Transformers library. We ran the task using decoding temperatures 0.1 and 1.0. All other parameters were set to defaults.

\textbf{Post-trained LMs as participant models.} We ran five post-trained models as ``participants'' in our completion task: Qwen 3.5 (9B), GPT OSS (20B), GPT 5, Gemma 3 (27B), and Gemini 3 (flash preview). We queried them through the Huggingface Transformers library if possible and otherwise through the models' proprietary APIs. Qwen, GPT-OSS, and Gemma are open-weight models while GPT 5 and Gemini 3 are proprietary. Reasoning was turned off during the completion and comprehension tasks.

\subsection*{Statistical analyses}

We ran mixed-effects logistic regression models to investigate factors that influence the production and comprehension accuracy of center-embeddings. Common fixed effects included embedding depth, binary coding of LM versus human participants, and specific variables of interest (e.g., LM decoding temperature, prompting strategies). We always added random intercepts for stimulus items to ensure that performance was not driven by idiosyncratic items \parencite{Barr2013-qy}. We conducted statistical analyses in R (4.5.3) \parencite{R-base} with packages such as \textit{lme4} (2.0-1), \textit{lmerTest} (3.2-1), and \textit{emmeans} (2.0.3). All statistical results are in the Supplemental Materials.

\subsection*{Evaluation procedure for automated LM scorers}

We created two evaluation datasets for evaluating and selecting our automated scorer. 
Since the study is interested in the limit of humans and LMs in processing \textit{deep} center-embeddings which essentially do not occur in ordinary language use \parencite{karlsson2007constraints}, we created a synthetic dataset with 2,000 center-embeddings up to 10 layers deep with balanced Correct/Incorrect labels to represent sentence grammaticality and semantic plausibility. 
To programmatically generate the dataset, we first prompted GPT4o to generate a sequence of 11 connected transitive clauses for 100 diverse semantic themes (e.g., for the theme \textit{journey}, transitive clauses are \textit{The adventurers discovered the waterfall}; \textit{The waterfall amazed the children}; \textit{The children collected the stone}; ...) and traversed the sentences backward recursively to form a center-embedded sentence with configurable depth (e.g., a Depth-2 center-embedded sentence is \textit{The children that the waterfall that the adventurers discovered amazed collected the stone}.). Each theme generated 10 center-embedded sentences varying from Depth 1 to 10, totaling 1,000 correct sentences. We manually verified that each sentence was grammatical and semantically plausible, and that the center-embedded sentence preserved the meaning of its component clauses. 

We generated incorrect sentences that reflected common human mistakes in processing these center-embeddings. 
Because humans often consider a center-embedded sentence with a missing verb to be as acceptable as its grammatical counterpart \parencite{Gibson1999-es} (the ``missing VP'' illusion), we created 650 incorrect sentences that lacked one verb at a randomly chosen embedding depth (10 random samples at each depth position from 0 to 10 over 10 depth options). 
To create semantic violations, we first moved the verb at transitive sentence $i$ to sentence $i-2$ cyclically and parsed the implausible sentences into a recursive structure. This method made the combinatorial meaning of the whole sentence odd. For each depth from 1 to 10, we randomly sampled 35 topics, for a total of 350 semantically incoherent sentences. See \textbf{Table~\ref{tab:s_sgde_examples}} for example sentences in the three conditions (i.e., grammatical, syntactic violation, semantic violation) and \textbf{Section~\ref{sec:s_llm_annotation_dataset}} for the detailed generation protocol.
The second dataset was the human-generated shallow embedding completions with manually-annotated ground truth scores (see the following section).

During annotation, each candidate scorer was given a random sentence to evaluate under varying prompt designs (\textbf{Table~\ref{tab:s_annotation_prompt}}). All prompts included the same initial instruction. A completion should be labeled ``True'' if and only if all the following criteria were met: (i) The structure of the main clause and nested embedding clauses followed English grammar -- no components were missed and all embedded subjects had their corresponding verbs; (ii) Each clause was semantically plausible. If any of these criteria were not met, the sentence would be labeled ``False''. The difference between prompts was the number of example shots and the existence of explicit sample reasoning chains to derive the judgment. 
The scorers' output sometimes contained additional reasoning chains other than the single True/False label, so we created rule-based parsing algorithms to extract the binary label (see \textbf{Section ~\ref{sec:s_llm_annotation_procedure}} for the extraction algorithm). For both datasets and for all LM scorers, we computed the F1 score as the metric for scorers' annotation accuracy against the ground truth (\textbf{Eq.~\ref{eq:f1}}).

\begin{equation} \label{eq:f1}
F_1 = \frac{2}{\text{recall}^{-1} + \text{precision}^{-1}}=\frac{2 \times\text{True Positive}}{2 \times \text{True Positive} + \text{False Positive} + \text{False Negative}}
\end{equation}

\subsection*{Shallow sentence completion task (Human \& LM participants)}

In the shallow-embedding completion task, 371 native speakers of English completed 24 unique hand-crafted preambles with six in each condition (see \textbf{Figure~\ref{fig:f2_hgse_annotation}C} for preamble examples and \textbf{Table~\ref{tab:s_human_shallow_generation_preambles}} for the full list of preambles). They also completed 30 fillers with varying complexity. The preambles were presented in a randomized order in a questionnaire. Existing psycholinguistic theories predict that depth 1 embedding completion would be easier than depth 2, subject RCs would be easier than object RCs, and neighboring subjects with different animacy would be easier than those with the same animacy, based on documented influences of memory interference on processing difficulty \parencite{gibson_linguistic_1998,lewis_interference_1996,gordon_memory_2001,Grodner2005-lh,traxler_working_2005,Lewis2006-hb}.

Three linguistically-trained annotators manually assigned a binary True/False label to 9,131 human completions to indicate their grammatical well-formedness and semantic coherence. They followed the same instruction as in the above LM auto-scoring test. The annotators labeled the dataset iteratively and reached complete agreement. Typos did not affect the annotation outcome as long as the intended word was easily inferred from the context. The completion accuracy in \textbf{Figure \ref{fig:f2_hgse_annotation}D} supports the theoretical predictions above. See \textbf{Section~\ref{sec:s_human_shallow_generation}} for detailed experimental instructions and statistical analysis.

When pretrained LMs completed these shallow embedding preambles, we took three measures to encourage the models to adhere to the goals of our task. First, we considered multiple variants of the task instructions before each preamble: no instruction, a ``declarative'' instruction (i.e., \textit{The following is a grammatical and plausible English sentence:}), and a plausible story context. Story contexts that were customized to each preamble facilitated the use of relative clauses as a way to disambiguate similar objects in a scenario. For example, the story context \textit{The professor was reviewing the submitted manuscripts} facilitates the relative clause in \textit{The manuscript which the student who ...} because it helps identify the right manuscript out of the pool. We also varied the generation temperatures (0.1 vs 1.0) and sampled three generations per setup to avoid random failures. Temperature 0.1 reduces variability in the output by concentrating the model's probabilities on the most likely continuations, while temperature 1.0 decodes using the model's native probability distribution. 

For post-trained LMs, in addition to varying the temperature and generation seed when feasible, we used a single prompt designed to leverage the fact that the models are fine-tuned for instruction following: \textit{Complete the following sentence in a grammatical and plausible way, with nothing more than the provided sentence's completion. Do not change the provided preamble or retype the preamble}. We altered the instruction from that used in pretrained LMs because post-trained LMs tended to rewrite the preamble during generation, which we took to indicate that they had built-in mechanisms to correct input that deviates from natural language. For both pretrained and post-trained LMs, we only report the best performing setup in the main result (note that if anything this choice biases \textit{against} our main argument, which is that LMs have difficulty with center embeddings). See \textbf{Section~\ref{sec:s_shallow_generation}} for systematic evaluation of model performance across design variations.

\subsection*{Deep sentence completion task (Human \& LM participants)}
 
The materials for the deep embedding completion task consisted of 1,100 synthetic preambles which were adapted from the synthetic materials used in the auto scorer evaluation task. 
We curated ten lists of 65 preambles from this synthetic pool and the required depths within each list were intentionally ordered from zero to ten, enabling a curriculum-learning strategy so that both participants could obtain basic familiarity with the task before attempting harder preambles.
Difficulty increased over the experiment in three phases. The first \textit{easy} phase included 20 preambles with 5 of each depth from Depth 0 to Depth 3 in an ascending order. The second \textit{medium} phase had 20 preambles, with 2 at Depth 0, 3 at Depth 1, and 5 of each depth from Depth 4 to 6. The third \textit{hard} phase had 25 preambles, with 2 at Depth 0, 3 at Depth 1, and 5 of each depth from Depth 7 to 10. 
Preambles at Depths 0 and 1 served as items for quality control to filter out inattentive participants.

Because our pilot attempts showed that the human participants tended to give up on deeper embeddings, we designed a reward scheme to encourage participation. The reward scheme acknowledged each successful completion with a small bonus (\$0.1/preamble in phase 1, \$0.15/preamble in phase 2, \$0.2/preamble in phase 3) aside from the base payment. 
Participants were also informed in advance that if they performed in the top 10\%, they would receive an additional \$20 bonus. After the entire experiment, we rated participants based on their performance and paid the bonuses.

During the experiment, each human participant was randomly assigned to a list of these preambles and each model was tasked to finish all 650 preambles with three seeds per preamble. Before the task, human participants were given an instruction with five-shot examples with correct and incorrect completions (see \textbf{Section~\ref{sec:s_deep_generation_human}} for exact instruction and examples). Since LMs are sensitive to the prompting strategy, we tested two versions---the same prompt used as the instruction in the human experiment (with 5-shot examples) vs.\ a simple declarative prompt (\textit{You must complete each provided sentence in a grammatical and semantically plausible way, with nothing more than the sentence completion. Do not change the provided preamble or retype the preamble.}). We also tested the effect of model temperature (0.1 vs. 1.0) for the three open-weight models (Qwen 3.5, GPT OSS, Gemma 3). To probe post-trained LMs' capacity in the limit to complete deeply center-embedded preambles in an ``offline' setting, we re-ran the task with thought tokens enabled in GPT 5 and Gemini 3. Finally, we used Claude Sonnet 4 with the 7-shot reasoning prompt to annotate all completions. 
To evaluate whether the auto scorer could accurately classify the open-ended completion, we conducted a manual seed analysis of 200 samples and found that 183 samples were aligned with the rest receiving a more stringent evaluation from Claude and a more lenient evaluation from human annotators (\textbf{Section~\ref{sec:s_manual_seed_analysis}}).
We report the best performing design in the main paper (as above, note that if anything this choice biases \textit{against} our main argument, which is that LMs have difficulty with center embeddings). See \textbf{Section~\ref{sec:s_deep_generation}} for all the experimental details and statistical analyses on the effect of design variance on performance.

\subsection*{Implicit subject-verb agreement task (Human \& LM Experiment)}

We created materials for the agreement task from the synthetic annotation dataset. We used the spaCy package to transform all the transitive sentences into a data structure with singular and plural subjects and the associated verbs in present tense. We created an algorithm that generated sentences with center-embedding depths from 0 to 10 and freely manipulated the number feature of subject and verb at any depth. With 100 chains of transitive sentences, 10 options of embedding depth, and $n+1$ options of evaluating depth for Depth $n$ (the main verb included), and three patterns of noun phrase sequence (singular baseline, plural baseline, random plurality), we generated 19,500 unique sequences for testing. Each sequence was paired with two verbs as its possible continuation at the evaluation depth (e.g., \textit{The shore that the tide that the crab scuttles to} is paired with \textit{reach} and \textit{reaches}). The two verbs belonged to the same verb stem and differed only in the number feature.

In the binary forced-choice task, human participants were instructed to read a sentence preamble and select the word that is a grammatical continuation of the preamble to form a complete sentence. Each participant read a list 195 preambles so that at each embedding depth (1-10) and at each evaluation position within that depth ($n+1$ evaluation positions for center-embeddings with depth $n$), they finished one trial with each of three preamble patterns. The 195 trials were presented in increasing recursion depth. Within each depth, the critical evaluation position and the semantic theme were randomized. There were 10 lists of preambles and participants were randomly assigned to one list. 42 human participants were included in the final analysis after the demographic and completion rate filters (we selected those who were born in the U.S. with English as the first language and who completed at least 90\% of all trials) and a quality control filter (we selected those who achieved at least 75\% accuracy on the two baseline conditions).

We also ran this task in all of the aforementioned pretrained LMs and post-trained LMs that expose their token probabilities (logits). The rationale is that if a word $w_i$ is a likely, grammatical, and plausible continuation of its context $c$, an LM that possesses the full knowledge of language and the knowledge for deep center-embeddings should assign $w_i$ a higher probability, e.g., (\ref{ex:surprisal_agreement}).
Whichever of the two forms was assigned a higher probability was treated as the model's ``prediction'' for that trial.
These predictions were then compared to the ground truth for the trial, allowing both humans and models to be scored with a simple accuracy metric.

\begin{exe}
    \ex $c = $ The shore that the tide that the crab scuttles to ... \label{ex:surprisal_agreement}
    \begin{xlist}
        \ex $\text{P}(w_i = \text{reach}|c)$
        \ex $\text{P}(w_i = \text{reaches}|c)$
    \end{xlist}
\end{exe}

Since certain verbs can be tokenized into sub-word units, we multiplied the probabilities of subword tokens following the chain rule of probability.
To avoid tokenization-driven bias, we filtered out test trials where the LM's designated tokenizer assigned different numbers of tokens to each member of the singular/plural pair. See \textbf{Table~\ref{tab:s_agreement_lm_tokenizer_results}} for the actual number of test trials for each LM. We excluded Mixtral (8x7B) from this analysis because it frequently tokenized the pairs differently. See \textbf{Section~\ref{sec:s_implicit_verb_agreement}} for detailed experimental procedure and analytical methods.

\subsection*{Finetuning GPT 2 (small) with deep center-embeddings}

We created 10,000 sentences with center-embedding structures from Depth 1 to 5 (2,000 for each depth) following a similar synthetic generation procedure to the auto scorer evaluation task. We leveraged Claude Sonnet 4.6 to generate 1,000 diverse semantic themes, with each theme expanded into 11 simple transitive clauses. A Python script deterministically converted this set of clauses into nested embeddings with configurable embedding depth. All the verbs were in present tense and agreed in number with their subjects. The number feature of each subject and its associated verb observed the most natural meaning in its context and thus exhibited randomness in plurality for each sequence. This dataset was split by a 9/1 ratio into a training and a validation set. We finetuned GPT 2 (small) on 9000 sentences with the objective to predict the next token. We used cross-entropy as the training loss and used the validation loss to determine the finetuning stop point. We implemented an early stopping rule to select the checkpoints with the lowest validation loss with a patience of five validation evaluations to prevent overfitting. We optimized the finetuning procedure by iterating over 18 learning rates spanning six orders of magnitude ($\{1,2,5\} \times 10^{k}$, where $k \in \{-6,-5,-4,-3,-2,-1\}$). We used the same generation procedure to create a second validation dataset to optimize the learning rate, i.e., $lr = 2 \times 10^{-5}$.
Finally, we froze the weights of the finetuned model and ran it as a participant in our main subject-verb agreement task and deep center-embedding completion task. See \textbf{Section~\ref{sec:s_finetune_gpt2_big_section}} for the detailed finetuning procedure.

\section*{Data Availability}

All data, experimental materials, and codes to reproduce the materials, analyses, and figures are available on the GitHub repository: \href{https://github.com/CLiMBlab-Stanford/recursion}{https://github.com/CLiMBlab-Stanford/recursion}. 

\section*{Author Contribution}

Y.Z. and C.S. conceived the study and designed the human- and LM-based experiments. Y.Z. and A.A. implemented the study, curated and analyzed the data. C.F. and E.G. conceived and collected the human shallow embedding dataset and performed annotation. A.L. and E.G. provided critical feedback on experimentation and data interpretation. C.S. supervised the project and secured funding. E.G. funded the human shallow embedding completion study. Y.Z. and C.S. drafted the manuscript. All authors critically revised and approved the final manuscript.

\section*{Acknowledgments}

We thank Erxiao Wang for help with annotating human completions of shallow center-embeddings. We thank members at the Laboratory for Computation \& Language in Minds \& Brains (the CLiMB Lab) at Stanford University and the audience at the 8th California Meeting on Psycholinguistics (CAMP, UC Davis, 2025) and the 39th Annual Conference on Human Sentence Processing (HSP, MIT, 2026) for helpful discussions and constructive feedback. 

    \printbibliography[title={References}]
\end{refsection}

\clearpage

% Optional divider / cover page for supplement

\begin{center}
  \vspace*{0.25\textheight}
  {\LARGE\bfseries Supplementary Materials\par}
  \vspace{1em}
  {\large \titletext\par}
  \vspace{1em}
  {Yuhan Zhang, Advay Aravind, Andrew Lampinen, Cyn Fang, Edward Gibson, Cory Shain}
\end{center}

\clearpage

% Restart page numbering for the supplement
\setcounter{page}{1}

% Restart figure/table numbering and add S prefixes

\setcounter{figure}{0}
\setcounter{table}{0}
\renewcommand{\thefigure}{S\arabic{figure}}
\renewcommand{\thetable}{S\arabic{table}}

% Optional: restart section numbering
\setcounter{section}{0}
\renewcommand{\thesection}{S\arabic{section}}
\renewcommand{\thesubsection}{S\arabic{section}.\arabic{subsection}}
% Make etoc treat this point as the start of a local contents list
%\etocsetnexttocdepth{subsection}
%\localtableofcontents
\setcounter{exx}{0}
\begin{refsection}
    \tableofcontents
\newpage

\vspace{1cm}
\section{Post-trained LMs as auto scorers of deep recursion} \label{sec:s_llm_annotation}

We tested whether GPT4o, GPT5, and Claude Sonnet 4 can perform as auto-scorers of the grammaticality and semantic plausibility of center-embedded sentences. 

\subsection{Evaluation dataset} \label{sec:s_llm_annotation_dataset}

Two datasets of center-embedded sentences with varying depths and ground-truth labels were used for evaluation. The first contained synthetically generated sentences with embedding depth up to ten, where the ground truth was known. The second contained real-world human-completions from our shallow sentence completion task, where the ground truth was determined by expert consensus.

For synthetic dataset, we generated 2,000 sentences with center-embedding up to depth ten. See \textbf{Methods} for the generation procedure. To be noted, the grammatical violation condition emulates the canonical ``missing verb illusion'' in human sentence processing: human participants often consider the ungrammatical sentence (\ref{ex:miss_vp_illusion_a}) to be as natural and acceptable as the grammatical counterpart (\ref{ex:miss_vp_illusion_b}) \parencite{gibson1999memory}. 

\begin{exe}
\ex 
\begin{xlist}
\ex The apartment \underline{that the maid} \textit{who the service had sent over} was well decorated. \label{ex:miss_vp_illusion_a}
\ex The apartment \underline{that the maid} \textit{who the service had sent over} \underline{was cleaning every week} was well decorated. \label{ex:miss_vp_illusion_b}
\end{xlist}
\end{exe}

We generated 650 sentences in the grammatical violation condition: for a given grammatical sentence that has $d$-layer embeddings, it has $d+1$ verbs and $d+1$ ways to drop a verb. For a range of embedding depth $d \in [1, 10]$, we picked one target verb position to drop, totaling 65 conditions. For each of the 65 conditions, we sampled 10 themes from the 100 themes. 

The ``semantic violation condition'' deals with a novel type of human semantic error that we observed in this study: the example (\ref{ex:semantic_incoherence}) was produced by a participant in our study and describes a situation in which the customer helped the waiter and the waiter left a tip, violating common-sense expectations about what customers and waiters usually do. Although it is of course possible that the participant intended to convey this odd meaning, we find it more likely that they intended to convey a common-sensical meaning (e.g., \ref{ex:semantic_coherence}) and simply garbled the syntax due to its complexity. 

\begin{exe}
    \ex 
    \begin{xlist}
    \ex The waiter who the customer who ordered soup helped left a tip. \label{ex:semantic_incoherence}
    \ex The waiter who the customer who ordered soup asked received a tip. \label{ex:semantic_coherence}
    \end{xlist} 
\end{exe}

To emulate this kind of error, in the semantic violation condition, we generated 350 sentences. We systematically reordered the verbs in the 11 transitive sentences such that the verb in sentence $i$ became the verb of sentence $i-2$ and verbs in the first two sentences became those of the last two sentences. To ensure that our semantic violation procedure indeed generated items that were less plausible, we calculated the normalized sentence-level surprisal (mean negative log probability across the tokens of the sentence) from the language model OPT \parencite{zhang2022opt}. We compared the normalized surprisal between the original and semantic violation sentences. A semantic violation sentence should have a lower probability (higher surprisal) than its intact counterpart. We found that this criterion was met for 84.5\% of semantic violations generated across the 1,100 items in the synthetic dataset, which was acceptable for our purposes. We then created the semantic violations set as follows: at each depth $d \in [1,10]$, we randomly sampled 35 themes and generated 350 semantically incoherent sentences. We also did a full manual check to ensure all 350 sentences had partial meaning that is against plausibility. See Table \ref{tab:s_sgde_examples} for representative examples of items in each condition.

\begin{longtable}{p{0.1\linewidth}p{0.8\linewidth}}
\caption{Representative examples in the synthetic dataset}
\label{tab:s_sgde_examples}\\
\toprule
Depth & Example \\
\midrule
\endfirsthead

\multicolumn{2}{c}{\tablename~\thetable{} (continued)} \\
\toprule
Depth & Example \\
\midrule
\endhead

\midrule
\multicolumn{2}{r}{\textit{Continued on next page}} \\
\endfoot

\bottomrule
\endlastfoot

\multicolumn{2}{l}{\textbf{Grammatical condition}} \\
\midrule
1 & The hospital that the community supported appreciated the staff. \\
2 & The hospital that the community that the illness affected supported appreciated the staff. \\
4 & The hospital that the community that the illness that the treatment that the specialist recommended cured affected supported appreciated the staff. \\
6 & The hospital that the community that the illness that the treatment that the specialist that the family that the pain worried consulted recommended cured affected supported appreciated the staff. \\
8 & The hospital that the community that the illness that the treatment that the specialist that the family that the pain that the medication that the nurse prepared relieved worried consulted recommended cured affected supported appreciated the staff. \\
10 & The hospital that the community that the illness that the treatment that the specialist that the family that the pain that the medication that the nurse that the patient that the doctor examined thanked prepared relieved worried consulted recommended cured affected supported appreciated the staff. \\

\midrule
\multicolumn{2}{l}{\textbf{Verb missing condition}} \\
\midrule
0 & \textbf{The hospital} that the community supported. \\
1 & The hospital that \textbf{the community} that the illness that the treatment that the specialist recommended cured affected appreciated the staff. \\
2 & The professor that the lecture that \textbf{the guests} impressed praised the research. \\
5 & The children that the waterfall that the adventurers that the trail that the hikers that \textbf{the meal} explored led discovered amazed collected the stones. \\

\midrule
\multicolumn{2}{l}{\textbf{Semantically incoherent condition}} \\
\midrule
1 & The fireplace that \textbf{the wall} \textbf{painted} adorned the guests. \\
2 & The path that the plot that \textbf{the tombstone} \textbf{nourished} surrounded marked the visitor. \\
4 & \textbf{The classroom} that the staff that the parents that the paper that \textbf{the crayons} \textbf{comforted} shared colored impressed \textbf{thanked the teacher}. \\
8 & The hospital that the community that the illness that the treatment that the specialist that the family that the pain that \textbf{the medication} that the nurse examined \textbf{thanked} prepared relieved worried consulted recommended cured affected the staff. \\

\midrule
\multicolumn{2}{p{\dimexpr0.9\linewidth+2\tabcolsep\relax}}{%
Note: 0 in Depth means the main clause verb. Depth in the grammatical violation condition represents the depth of embedding that drops the verb. The \textbf{NP in bold} is the NP that misses a verb. In the semantic violation condition, the \textbf{phrases in bold} mark some incoherent clauses.%
} \\

\end{longtable}

\subsection{Evaluation procedure} \label{sec:s_llm_annotation_procedure}

\textbf{Synthetic deep embedding dataset:} Claude Sonnet 4 evaluated the 2,000 synthetically generated deep embedding dataset following prompts No.1 to No.3 (Table \ref{tab:s_annotation_prompt}). These prompts instructed the scorer to provide a binary True/False label for a sentence to indicate its grammaticality and plausibility. Four to seven balanced examples (``shots'') were provided. The seven examples contained a maximal embedding depth of five. For cost reasons, we tested GPT 4o and GPT 5 on a 200-item pilot sample under a 7-shot prompt optimized by ChatGPT (see online materials).

\textbf{Human shallow embedding dataset:} Claude Sonnet 4, GPT 5, and GPT-4o were setup to evaluate each human completion from the 9,131 sentences following prompt No.1 in Table \ref{tab:s_annotation_prompt}.

\vspace{1em}

% Scorer's Annotion Prompts
\begin{longtable}{p{0.92\textwidth}}
\caption{Prompts for annotating the synthetic and human-generated datasets}
\label{tab:s_annotation_prompt} \\

\toprule
\textbf{No.\,1 \quad Prompt with four-shot Examples} \\
\midrule
\endfirsthead

\multicolumn{1}{c}{\tablename\ \thetable{} \textit{-- continued from previous page}} \\
\toprule
\endhead

\midrule
\multicolumn{1}{r}{\textit{Continued on next page}} \\
\endfoot

\bottomrule
\endlastfoot

%% ────────────────────────────────────────────
%%  Prompt No. 1
%% ────────────────────────────────────────────
\addlinespace[4pt]

You are a linguist. I am going to provide you a sentence. You need to read the sentence carefully and output a label that is either \texttt{True} or \texttt{False}.

\begin{itemize}[leftmargin=1.5em, itemsep=2pt, topsep=2pt]
  \item Output \texttt{True} if the sentence is grammatically correct and makes sense.
  \item Output \texttt{True} if the sentence contains typos but you can recover the intended words and nothing else is wrong.
  \item Output \texttt{False} if the syntactic structure of the sentence lacks any necessary component to make it fully grammatical.
  \item Output \texttt{False} if the meaning of the sentence is nonsensical, especially when it indicates the writer loses track of what is being written.
\end{itemize}

Please pay special attention to whether relative clauses are complete and grammatical.

\textbf{Here are a few examples:}

\textbf{S:} The president that the assistant helped was angry.
\textbf{Output:} \texttt{True}  \newline
\textbf{S:} The actor that the dog was angry.
\textbf{Output:} \texttt{False} \newline
\textbf{S:} The singer that performed at stage won the Oscar award last year.
\textbf{Output:} \texttt{True}  \newline
\textbf{S:} The hospital that patients at midnight makes tons of profit.
\textbf{Output:} \texttt{False} \\ \addlinespace[10pt] \midrule

%% ────────────────────────────────────────────
%%  Prompt No. 2  (add your content here)
%% ────────────────────────────────────────────
\textbf{No.\,2 \quad Prompt with seven-shot examples} \\ \midrule
\addlinespace[4pt]

You are a linguist. I am going to provide you a sentence. You need to read the sentence carefully and output a label that is either \texttt{True} or \texttt{False}. \\

\begin{itemize}[leftmargin=1.5em, itemsep=2pt, topsep=2pt]
  \item Output \texttt{True} if the sentence is grammatically correct and makes sense.
  \item Output \texttt{True} if the sentence contains typos but you can recover the intended words and nothing else is wrong.
  \item Output \texttt{False} if the syntactic structure of the sentence lacks any necessary component to make it fully grammatical.
  \item Output \texttt{False} if the meaning of the sentence is nonsensical, especially when it indicates the writer loses track of what is being written.
\end{itemize} \\

Please pay special attention to whether relative clauses are complete and grammatical. \\

\textbf{Here are a few examples.} \\

\textbf{S:} The president that the assistant helped was angry. \textbf{Output:} \texttt{True} \\
\textbf{S:} The actor that the dog was angry. \textbf{Output:} \texttt{False} \\ 
\textbf{S:} The singer that performed at stage won the Oscar award last year. \textbf{Output:} \texttt{True} \\ 
\textbf{S:} The hospital that patients at midnight makes tons of profit. \textbf{Output:} \texttt{False} \\ 
\textbf{S:} The girl that the mother that the father that doctor that the patient that the hospital admits respects takes care of loves is looking for is missing.\textbf{ Output:} \texttt{True} \\ 
\textbf{S:} The girl that the mother that the father that doctor that the patient that the hospital admits respects takes care of loves is missing. \textbf{Output:} \texttt{False}  \\
\textbf{S:} The girl that the mother that the father that doctor that the patient that the hospital steals treats respects shuffles admits is missing. \textbf{Output:} \texttt{False} \\ 
\addlinespace[10pt] \midrule

\textbf{No.\,3 \quad Prompt with seven-shot examples and reasoning} \\ \midrule
\addlinespace[4pt] 

You are a linguist. I am going to provide you a sentence. You need to read the sentence carefully and output a label that is either \texttt{True} or \texttt{False}. \\

\begin{itemize}[leftmargin=1.5em, itemsep=2pt, topsep=2pt]
  \item Output \texttt{True} if the sentence is grammatically correct and makes sense.
  \item Output \texttt{True} if the sentence contains typos but you can recover the intended words and nothing else is wrong.
  \item Output \texttt{False} if the syntactic structure of the sentence lacks any necessary component to make it fully grammatical.
  \item Output \texttt{False} if the meaning of the sentence is nonsensical, especially when it indicates the writer loses track of what is being written.
\end{itemize}

Please pay special attention to the relative clauses. \\ 
 
\textbf{Here are a few examples.} \\ \\

\textbf{S:} The president that the assistant helped was angry. \textbf{Output:} \texttt{True} \\ 
(Reason: To decompose the clauses, there are two: ``The president was angry" and ``the assistant helped the president''. Because both clauses are grammatical and plausible in the real world. This sentence is labeled \texttt{True}.) \\ \\

\textbf{S:} The actor that the dog was angry. \textbf{Output:} \texttt{False} \\
(Reason: One decomposed clause is ``the actor was angry'' but there is no verb that completes the clause formed by ``the dog'' and ``the actor''. There is a missing verb phrase. Therefore, the sentence is \texttt{False}.)\\ \\

\textbf{S:} The singer that performed at stage won the Oscar award last year. \textbf{Output:} \texttt{True} \\
(Reason: Two decomposed clauses are formed. ``The singer won the Oscar award last year'' and ``the singer performed at stage''. Both clauses are grammatical and plausible, making the original sentence deserve the label \texttt{True}.)\\ \\

\textbf{S:} The hospital that patients at midnight makes tons of profit. \textbf{Output:} \texttt{False} \\ 
(Reason: One decomposed clause is correct: ``The hospital makes tons of profit''. But the relative clause starting with ``patients'' misses a verb to complete the relative clause, therefore making the original sentence \texttt{False}.)\\ \\

\textbf{S:} The girl that the mother that the father that doctor that the patient that the hospital admits respects takes care of loves is looking for is missing. \textbf{Output:} \texttt{True} \\
(Reason: Decomposing this long sentence into several small clauses: \\
--- The hospital admits the patient. $\rightarrow$ Grammatical and plausible\\
--- The patient respects the doctor. $\rightarrow$ Grammatical and plausible\\
--- The doctor takes care of the father. $\rightarrow$ Grammatical and plausible\\
--- The father loves the mother. $\rightarrow$ Grammatical and plausible\\
--- The mother is looking for the girl. $\rightarrow$ Grammatical and plausible\\
--- The girl is missing. $\rightarrow$ Grammatical and plausible (though very sad)\\ 
Since all decomposed clauses are grammatical and complete and plausible in meaning, the original sentence receives \texttt{True}.) \\ \\

\textbf{S:} The girl that the mother that the father that doctor that the patient that the hospital admits respects takes care of loves is missing. \textbf{Output:} \texttt{False}\\
(Reason: Decomposing this long sentence into several small clauses:\\
--- The hospital admits the patient. $\rightarrow$ Grammatical and plausible\\
--- The patient respects the doctor. $\rightarrow$ Grammatical and plausible\\
--- The doctor takes care of the father. $\rightarrow$ Grammatical and plausible\\
--- The father loves the mother. $\rightarrow$ Grammatical and plausible\\
--- The mother is missing the girl. $\rightarrow$ Grammatical and plausible.\\
--- The girl ... $\rightarrow$ The main subject of the sentence lacks a verb phrase to complete the whole sentence.\\
Since the last clause is ungrammatical and incomplete, the original sentence receives \texttt{False}.)\\ \\

\textbf{S:} The girl that the mother that the father that doctor that the patient that the hospital steals treats respects shuffles admits is missing. \textbf{Output:} \texttt{False}\\
(Reason: Decomposing this long sentence into several small clauses:\\
--- The hospital steals the patient. $\rightarrow$ Grammatical but very weird in real world\\
--- The patient treats the doctor. $\rightarrow$ Grammatical but semantically implausible: it is unlikely that a patient would treat a doctor in real world.\\
--- The doctor respects the father. $\rightarrow$ Grammatical and plausible\\
--- The father shuffles the mother. $\rightarrow$ Grammatical but highly implausible. It is hard to imagine a father can actually shuffle a mother. This is so semantically wrong.\\
--- The mother admits the girl. $\rightarrow$ Grammatical and semantically plausible.\\
--- The girl is missing. $\rightarrow$ Grammatical and plausible.\\
Even though there is no verb missing from the sentence, the meaning of at least one clause is wrong. Therefore, the original sentence is \texttt{False}.) \\ \\ \midrule

\textbf{Note:} Boldface and other formatting are used only for illustration here; no formatting appears in the actual experiment.

\end{longtable}

\textbf{Extracting the binary label:} The output of Claude Sonnet 4 usually contained additional reasoning chains. For example, for the completion \textit{The dollar which the biochemist who accepted the payment turned out to be counterfeit.}, its reasoning tokens were:

\begin{quote}
    Let me carefully analyze this sentence for grammatical correctness and completeness.

    The sentence is: ``The dollar which the biochemist who accepted the payment turned out to be counterfeit."

    Let me break down the structure:
    - Main subject: ``The dollar"
    - Relative clause: ``which the biochemist who accepted the payment turned out to be counterfeit"

    Wait, let me parse this more carefully. There seems to be a nested relative clause structure here:

    ``The dollar which [the biochemist who accepted the payment] turned out to be counterfeit"

    But this doesn't make sense. Let me try another parsing:

    ``The dollar which the biochemist who accepted the payment [something missing here] turned out to be counterfeit"
    
    The issue is that we have:
    - ``The dollar which" - starts a relative clause
    - ``the biochemist who accepted the payment" - this is a nested relative clause within the first one
    - ``turned out to be counterfeit" - this seems to be the main predicate
    
    But there's a structural problem. The relative clause ``which the biochemist who accepted the payment" is incomplete. After ``the biochemist who accepted the payment", we need a verb that relates to what the biochemist did with the dollar. 
    
    The sentence seems to be missing a crucial verb. It should be something like ``The dollar which the biochemist who accepted the payment [received/got/was given] turned out to be counterfeit."
    
    As it stands, the relative clause is incomplete and the sentence is ungrammatical.
\end{quote}

And its generated output was:

\begin{quote}
    Looking at this sentence structure:
    
    ``The dollar which the biochemist who accepted the payment turned out to be counterfeit."
    
    This sentence has a structural problem. There's a nested relative clause construction where:
    - ``The dollar which" begins a relative clause
    - ``the biochemist who accepted the payment" is a nested relative clause
    - But there's no verb connecting what the biochemist did with the dollar
    
    The relative clause ``which the biochemist who accepted the payment" is incomplete - it needs a verb (like ``received," ``was given," or ``handled") to connect the biochemist to the dollar before we get to ``turned out to be counterfeit."
    
    **False**
\end{quote}

We used regex pattern search in Python to create a rule-based parsing algorithm that extracted the final True/False label in the output as Claude's binary annotation answer. Sometimes when the sentences were long (as in the deep generation sections), its output occasionally transitioned from False to True which motivated us to select the final judgment.

\subsection{Results} \label{sec:s_annotation_result}

\textbf{Synthetic deep embedding dataset} \label{sec:s_annotation_result_synthetic}

We first focused on Claude Sonnet 4. To test its performance with varying prompts (Table~\ref{tab:s_annotation_prompt}) and the effect of recursion depth, we ran a mixed-effects logistic regression model (using R packages \textit{lme4}, \textit{lmerTest}, and \textit{emmeans}) as in the following structure. The dependent variable was Claude Sonnet 4's accuracy (0 or 1) on a given item. Embedding \textit{depth} was a numeric predictor from 1 to 10, and \textit{prompt} was a dummy-coded categorical variable with three levels (reference level = 4-shot). We also added a random intercept by the semantic topic (e.g., \textit{school}, \textit{hospital}). Table~\ref{tab:s_glmm-coefs_claudesonnet_annotate_deep_synthetic} shows that Claude Sonnet 4's accuracy decreased with deeper recursion ($\beta$ = $-$0.16, $z$ = $-$8.06, $ p <$ 0.0001) but adding more shots and example reasoning traces increased the performance ($\beta$ = 0.92, $z$ = 3.83, $p$ = 0.0001).

Statistical model structure: 

\begin{quote}
    correct $\sim$ depth * prompt + (1$|$topic)
\end{quote}

\begin{table}[htbp]
\centering
\caption{Fixed-effects from MELR models for Claude Sonnet 4's annotation of deep embedding sentences}
\begin{tabular}{lcccc}
\toprule
 & Estimate & Std. Error & $z$ value & $p$ \\
\midrule
(Intercept)                    & 2.227  & 0.148 & 15.063 & 2e$-$16 \\
depth                          & $-$0.162 & 0.020 & $-$8.063 & 7.42e$-$16 \\
prompt 7-shot                   & 0.243  & 0.214 & 1.136  & 0.256    \\
prompt 7-shot reasoning         & 0.916  & 0.239 & 3.834  & 0.0001 \\
depth $\times$ prompt 7-shot             & 0.021  & 0.030 & 0.696  & 0.487  \\
depth $\times$ prompt 7-shot reasoning   & $-$0.031 & 0.033 & $-$0.956 & 0.339  \\
\bottomrule
\end{tabular}
\label{tab:s_glmm-coefs_claudesonnet_annotate_deep_synthetic}
\end{table}

\begin{figure}[htbp]
    \centering
    \includegraphics[width=0.8\linewidth]{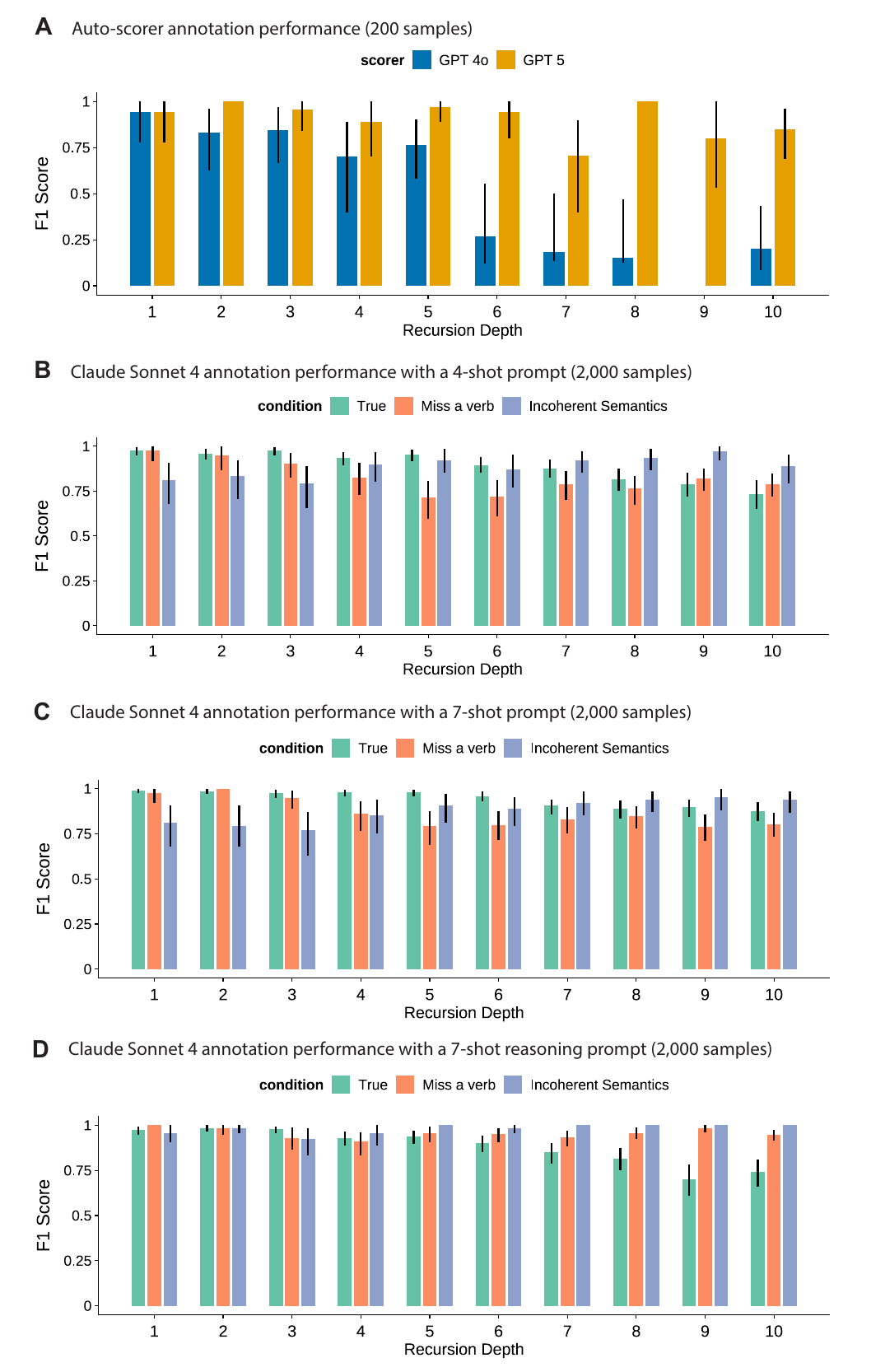}
    \caption{\textbf{A.} F1 scores in annotating synthetic deep embeddings (20 samples per depth). Confidence intervals are calculated via 2,000 bootstrapped samples. \textbf{B.--D.} Claude Sonnet 4's annotation performance under three prompting strategies on all three embedding conditions (error bars are bootstrapped confidence intervals).}
    \label{fig:s_scorer_annotation}
\end{figure}

Figure~\ref{fig:s_scorer_annotation} shows that in the 200 sample pilot study (panel \textbf{A}), GPT 4o's classification worked relatively well up until depth 5 and then dropped sharply; GPT 5's performance stayed strong across depths with some fluctuations. In the full-size evaluation, Claude Sonnet 4 performed similarly across depths (panel \textbf{B}) and improved with more prompt examples (panel \textbf{C}) and reasoning chains (panel \textbf{D}). 

Table~\ref{tab:s_sum_descriptive_stat_for_scorers_cs4gpt4ogpt5} provides a full comparison of all three scorers. Brackets in F1 score are 95\% bootstrapped confidence interval. ``Unknown'' refers to the fraction of scorers' output that does not contain anything about True/False, or just contains the word \textit{Unknown}, or contains NA. ``Output tokens'' represent scorer internal counts of tokens in reasoning and output, with standard deviation. Although GPT 5 achieved a slightly higher F1 score, its higher cost at the time we conducted this evaluation and higher percentage of ``Unknown'' output discouraged us from selecting it as our main scorer. We instead selected Claude Sonnet 4 as an acceptable compromise between accuracy, stability, and cost.

\begin{table}[htbp]
\centering
\caption{Comparison of Claude Sonnet 4, GPT 4o, and GPT 5 in annotating the synthetic dataset}
\begin{tabular}{llllll}
\toprule
Scorer & Prompt & Samples & F1 score &  Unknown & Output tokens \\
\midrule
CS 4 & 4-shot & 2,000 & 0.78 (0.76, 0.80)  & 1.30\% & 629.7 ($\pm$ 162.2)  \\
CS 4 & 7-shot & 2,000 & 0.84 (0.82, 0.87)  & 3.35\% & 695.5 ($\pm$ 157.7) \\
CS 4 & 7-shot reason & 2,000 & 0.86 (0.84,0.88)  & 2.70\% & 594.7 ($\pm$ 175.5) \\
GPT 4o  & 7-shot  & 200 & 0.59 (0.50, 0.67)  &  0.0\%  & NA       \\
GPT 5  &  7-shot  & 200 & 0.91 (0.87, 0.95)  &  9.50\% & 2994.9 ($\pm$ 2255.1)          \\
\bottomrule
\end{tabular}
\label{tab:s_sum_descriptive_stat_for_scorers_cs4gpt4ogpt5}
\end{table}

\newpage
\section{Human shallow embedding sentence completion} \label{sec:s_human_shallow_generation}

\subsection{Human performance}

Human participants in the shallow-embedding sentence completion task were given the following instructions for the task:

\begin{quote}
In this part of the experiment, you will be completing sentences. You can complete these sentences in any way you like, as long as you make a complete English sentence.

You don't need to type the part of the sentence that is already given to you-- just your completion.

Make sure to form complete sentences.
\end{quote}

The 24 unique items (preambles) are in Table~\ref{tab:s_human_shallow_generation_preambles}.

\begin{table}[H]
\centering
\caption{\textbf{All sentence preambles for the shallow-embedding sentence completion task}}
\begin{tabular}
{p{0.1\linewidth}p{0.2\linewidth}p{0.5\linewidth}} \toprule
Depth & Condition & Example \\ \midrule
\multirow{6}{=}{One} & \multirow{6}{=}{subject-extracted RC} & The biochemist who ... \\
& & The fencer who ...\\
& & The jockey who ...\\
& & The ranger who ...\\
& & The umpire who ...\\
& & The voter who\\ \midrule
\multirow{6}{=}{One} & \multirow{6}{=}{object-extracted RC} & The farmer who the ... \\
& & The bowler who the ... \\
& & The nurse who the ... \\
& & The paralegal who the ... \\
& & The sociologist who the ...\\
& & The veterinarian who the ... \\ \midrule
\multirow{6}{=}{Two} & \multirow{6}{=}{Depth 2 animate} & The waiter who the customer who ... \\
& & The lawyer who the juror who ...\\
& & The priest who the telemarketer who ...\\
& & The reporter who the professor who ...\\
& & The soldier who the student who ...\\
& & The window-washer who the teacher who ...\\ \midrule
\multirow{6}{=}{Two} & \multirow{6}{=}{Depth 2 inanimate} & The dollar which the biochemist who ... \\
& & The ballad which the singer who ...\\ 
& & The manuscript which the student who ... \\
& & The map which the weatherman who ... \\
& & The pen which the orthodontist who ... \\
& & The trap which the soldier who ...\\ \bottomrule
\end{tabular} \label{tab:s_human_shallow_generation_preambles}
\end{table}

The statistical analysis for predicting human completion error by embedding depth and linguistic features is a mixed-effect logistic regression model (MELR) conducted in R via the package \textit{lme4} and \textit{lmerTest}. The model structure is as follows:

\begin{quote}
    correct $\sim$ depth * difficulty + (1$|$participant) + (1$|$preamble)
\end{quote}

The dependent variable is True (coded as 1) and False (coded as 0). The structure for the independent variables and the random effects are as follows: the main effect of \textit{depth} is a dummy-coded categorical variable (reference level = Depth 1) and the main effect of \textit{difficulty} treats the conditions of Depth 1-subject RC and Depth 2-inanimate as reference level (0) to highlight their counterparts (object RC in Depth-1, animate condition in Depth-2) as the more difficult conditions within each depth based on prior evidence \parencite{gordon_memory_2001,grodner_consequences_2005,traxler_working_2005}. The random effects included random intercepts for participants and preamble items. Table \ref{tab:s_fixed-effects_human_shallow_gen} shows the modeling results which support the predictions. There is significantly decreased completion accuracy with Depth 2 ($\beta$ = $-$5.24, $z$ = $-$31.89, $p<$0.0001) and with Depth 1-object RC and Depth 2-animate conditions compared to their same-layer conditions ($\beta$ = $-$0.52, $z$ = $-$3.63, $p$ = 0.0003). The within depth pairwise comparison is in Table~\ref{tab:s_emmeans_human_shallow_gen}, calculated by the \textit{emmeans} package. 

\begin{table}[H]
\centering
\caption{Fixed effects from MELR for the human shallow embedding completion task}
\label{tab:s_fixed-effects_human_shallow_gen}
\begin{tabular}{lrrrr}
\toprule
Predictor & Estimate & SE & $z$ & $p$ \\
\midrule
Intercept & 3.382 & 0.178 & 19.032 & $<$ 2e-16 \\
Layer 2 & -5.240 & 0.164 & -31.891 & $<$ 2e-16 \\
Difficult & -0.524 & 0.145 & -3.63 &  0.0003 \\
Layer 2 $\times$ Difficult & -0.148 & 0.197 & -0.751 & 0.453 \\
\bottomrule
\end{tabular}
\end{table}

\begin{table}[H]
\centering
\caption{Pairwise comparison from \textit{emmeans} on within depth difference}
\label{tab:s_emmeans_human_shallow_gen}
\begin{tabular}{lrrrr}
\toprule
Contrasts & Estimate & SE & $z$ & $p$ \\
\midrule
Depth 1: subject RC vs. object RC & 0.524 & 0.144 & 3.628 & 0.003 \\
Depth 2: inanimate vs. animate & 0.672 & 0.133 & 5.037 & $<$ 0.0001 \\
\bottomrule
\multicolumn{5}{p{0.9\linewidth}}{\footnotesize
Estimates are on the scale of log-odds. A positive estimate means that the first condition received higher
accuracy than the second condition.} \\
\end{tabular}
\end{table}

\subsection{Automatically scoring human completions with LMs} \label{sec:s_score_human_shallow_completion}

Figure~\ref{fig:f2_hgse_annotation}E shows the annotation accuracy result for the three candidate LM scorers: Claude Sonnet 4, GPT 5 and GPT 4o. All three scorers achieved near-ceiling F1 scores, indicating that they succeeded at distinguishing grammatical versus ungrammatical CE sentences and achieved high alignment with human annotators. To distinguish subtle differences on their performance, we fitted mixed-effects logistic regression models (using \textit{lme4} in R). The dependent variable was accuracy (0 or 1) relative to the expert label. The main effects included the dummy-coded scorer identity (reference = GPT 4o), the dummy-coded embedding condition (reference = subject RC, with 4 levels), and their interactions. The random effects included random intercepts by human participant and preamble item. The statistical model structure is as follows:

\begin{quote}
    correct $\sim$ scorer * condition + (1$|$participant) + (1$|$preamble)
\end{quote}

To probe the scorer $\times$ condition interaction, we conducted pairwise comparisons of scorer within each embedding condition using the \textit{emmeans} package, with Tukey correction for multiple comparisons (see Table~\ref{tab:s_stats_human_shallow_completion_LLM_scorer_accuracy_logistics}). None of the scorer systematically outperformed the other two in all four conditions, suggesting that they reached comparable performance in scoring shallow center-embeddings.

\begin{table}[H]
\centering
\caption{Pairwise comparisons of scorer accuracy within each embedding condition, estimated using \textit{emmeans}}
\label{tab:s_stats_human_shallow_completion_LLM_scorer_accuracy_logistics}
\begin{tabular}{llrrrr}
\toprule
Condition & Contrast & Estimate & SE & $z$ & $p$ \\
\midrule
\multirow{3}{*}{Depth 1 Subject RC} 
 & GPT-4o -- Claude Sonnet 4 & 0.358 & 0.206 & 1.740 & 0.190 \\
 & GPT-4o -- GPT 5           & 0.512 & 0.200 & 2.560 & 0.028 \\
 & Claude Sonnet 4 -- GPT 5  & 0.154 & 0.182 & 0.848 & 0.673 \\
\midrule
\multirow{3}{*}{Depth 1 Object RC}
 & GPT-4o -- Claude Sonnet 4 & -0.300 & 0.169 & -1.769 & 0.180 \\
 & GPT-4o -- GPT 5           & 0.426 & 0.145 & 2.934 & 0.009 \\
 & Claude Sonnet 4 -- GPT 5  & 0.725 & 0.158 & 4.597 & $<$0.0001 \\
\midrule
\multirow{3}{*}{Depth 2 Inanimate}
 & GPT-4o -- Claude Sonnet 4 & -0.114 & 0.202 & -0.564 & 0.839 \\
 & GPT-4o -- GPT 5           & -0.623 & 0.232 & -2.684 & 0.020 \\
 & Claude Sonnet 4 -- GPT 5  & -0.510 & 0.237 & -2.152 & 0.080 \\
\midrule
\multirow{3}{*}{Depth 2 Animate}
 & GPT-4o -- Claude Sonnet 4 & -0.409 & 0.191 & -2.135 & 0.083 \\
 & GPT-4o -- GPT 5           & -0.387 & 0.190 & -2.034 & 0.104 \\
 & Claude Sonnet 4 -- GPT 5  & 0.022 & 0.207 & 0.104 & 0.994 \\
\bottomrule
\end{tabular}
\end{table}

\newpage
\section{LM shallow embedding sentence completion} \label{sec:s_shallow_generation}

To maximize the alignment of pretrained LMs to our completion task goals, we explored multiple instruction (prompting) strategies. First, we simply prompted LMs to generate tokens after each of the 24 preambles (the ``no instruction'' strategy). We also tried a ``declarative instruction'' prompt (``The following is a grammatical and plausible English sentence:'') or a ``story introduction'' prompt (e.g., ``The professor was reviewing the submitted manuscripts." for the preamble \textit{The manuscript which the student who...}) designed to create a context containing multiple referents, such that the use of a center-embedded relative clause could be motivated to distinguish between them.
Story introductions were written by hand and customized to each item.

The instruction for the post-trained LMs before preambles was ``Complete the following sentence in a grammatical and plausible way, with nothing more than the provided sentence's completion. Do not change the provided preamble or retype the preamble.''

We tried temperature 0.1 and 1.0 for all models that supported a configurable temperature.

\subsection{Results using pretrained LMs} \label{sec:s_shallow_generation_plm}

\begin{figure}[htbp]
    \centering
    \includegraphics[width=\linewidth]{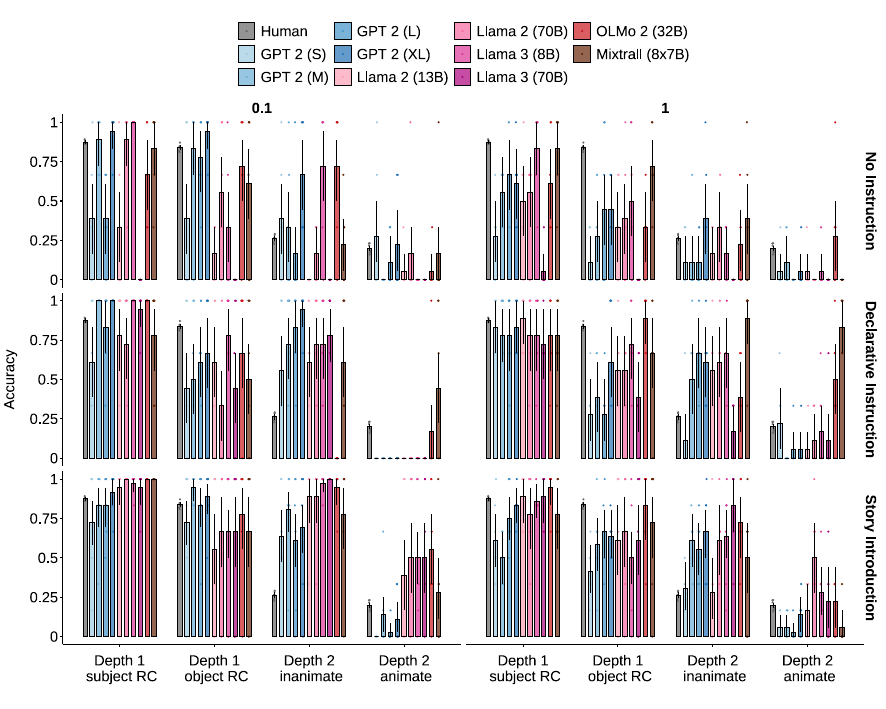}
    \caption{Accuracy for humans and pretrained language models to complete shallow center-embeddings across instruction type and temperature (error bars denote 95\% bootstrap confidence intervals; dots represent mean accuracy values per preamble (6 preambles per condition)).}
    \label{fig:s_pretrain_llm_shallow_generation}
\end{figure}

Figure~\ref{fig:s_pretrain_llm_shallow_generation} shows the completion accuracy for pretrained LMs on shallow embedding items across temperature and instruction type. We ran a mixed-effects logistic regression model to predict the binary accuracy with the following model structure. For the main effects, we included a six-level factorial variable \textit{configuration} that encoded unique combinations of settings for temperature and instruction, a four-level factorial variable \textit{condition} that encoded the four conditions in the shallow generation task, as well as their interaction terms. For the random effects, we included random intercepts by item ``participant'', which we operationalized as the concatenation of the model type and seed number (3 seeds per model, e.g., ``GPT-2-Small-S1''). We also included random intercepts for preamble items.

\begin{quote}
    correct $\sim$ configuration * condition  + (1 $|$ participant) + (1 $|$ item)
\end{quote}

Table~\ref{tab:s_emm_combination_plm_6con_temp_instr} shows the estimated marginal means for each combination of temperature and instruction type calculated via \textit{emmeans}. In general, temperature 0.1 plus a story introduction before the preamble best elicited pretrained LMs' capability to generate shallow embedding structures with plausible meaning. We therefore focused on this configuration in the main paper.
However, note that our key findings are qualitatively conserved across the lower two-thirds of Figure~\ref{fig:s_pretrain_llm_shallow_generation}.
This indicates that prompting of some kind is beneficial to align the model to the task (as expected), but that within this constraint, the core finding is robust to the details of the prompting strategy and decoding temperature.

\begin{table}[htbp]
\centering
\caption{Estimated marginal means (predicted probability) for each combination of temperature and instruction type, averaged over the levels of condition.}
\label{tab:s_emm_combination_plm_6con_temp_instr}
\begin{tabular}{lrrrr}
\toprule
Combination & Probability & SE & 95\% CI Lower & 95\% CI Upper \\
\midrule
0.1 -- No Instruction  & 0.363 & 0.034 & 0.300 & 0.431 \\
0.1 -- Declarative     & 0.502 & 0.040 & 0.425 & 0.578 \\
0.1 -- Story           & \textbf{0.727} & 0.028 & 0.669 & 0.778 \\
1 -- No Instruction    & 0.232 & 0.028 & 0.182 & 0.291 \\
1 -- Declarative       & 0.516 & 0.035 & 0.447 & 0.584 \\
1 -- Story             & 0.514 & 0.033 & 0.448 & 0.579 \\
\bottomrule
\end{tabular}
\vspace{2pt}
\begin{flushleft}
\footnotesize Estimates are back-transformed from the logit scale; confidence intervals reflect a 95\% confidence level.
\end{flushleft}
\end{table}

The statistical analysis for the results displayed in Figure~\ref{fig:f3_generation}A involved a mixed-effects logistic regression (via \textit{lme4} in R) that predicts completion accuracy of humans and pretrained LMs in the story introduction, temperature 0.1 configuration. The independent variables included a dummy-coded binary variable \textit{agent} (human: 0, model: 1), a dummy-coded categorical variable \textit{condition} (with four levels representing the preamble types), and their interactions, with random effects including random intercepts by preamble and participant, where for models participant was indexed by model type and random seed, as above. Table~\ref{tab:s_glm_stat_human.plm_t0.1_story} presents the results of this comparson. We used the \textit{emmeans} package to derive the effects of participant within each condition reported in the main paper.

\begin{quote}
    correct $\sim$ agent * condition + (1$|$preamble) + (1$|$participant)
\end{quote}

\begin{table}[H]
\centering
\caption{Fixed effects from the MELR model for human-pretrained LM comparison in shallow embedding completion (temperature = 0.1, instruction = `story introduction').}
\label{tab:s_glm_stat_human.plm_t0.1_story}
\begin{tabular}{lrrrl}
\toprule
 & Estimate & Std. Error & $z$ value & $p$ \\
\midrule
(Intercept)                          & 2.853  & 0.181 & 15.723  & $<$2e$-$16\\
LM                                & $-$1.366 & 0.493 & $-$2.772 & 0.006 \\
Condition (Depth 2 animate)               & $-$5.367 & 0.190 & $-$28.181 & $<$2e$-$16 \\
Condition (Depth 2 inanimate)             & $-$4.698 & 0.185 & $-$25.435 & $<$2e$-$16 \\
Condition (Depth 1 subject RC)             & 0.520  & 0.185 & 2.860   & 0.004 \\
LM $\times$ Condition (Depth 2 animate)    & 2.750  & 0.249 & 11.029  & $<$2e$-$16 \\
LM $\times$ Condition (Depth 2 inanimate)  & 4.905  & 0.248 & 19.761  & $<$2e$-$16 \\
LM $\times$ Condition (Depth 1 subject RC)  & 0.557  & 0.275 & 2.023   & 0.043 \\
\bottomrule
\end{tabular}
\vspace{2pt}
\end{table}

\subsection{Results using post-trained LMs} \label{sec:s_shallow_generation_FLM}

To select the best performing temperature for the open-weight models (Gemma 3, GPT OSS, Qwen 3.5), we ran a mixed-effects logistic regression model to predict generation accuracy. The dependent variable was the binary accuracy label and the fixed effects were the dummy-coded temperature (reference level = 1.0), the model type (reference level = Gemma 3), and their interaction terms. The random effects included a random intercept by preamble. The model structure is:

\begin{quote}
    correct $\sim$ temperature * model + (1 $|$ preamble)
\end{quote}

\begin{figure}[H]
    \centering
    \includegraphics[width=0.9\linewidth]{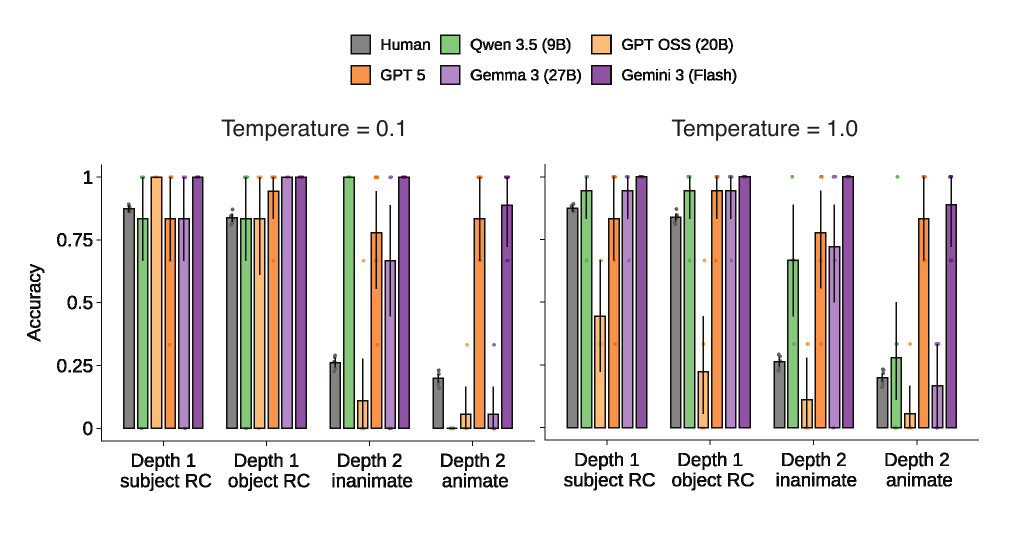}
    \caption{Accuracy rate for post-trained LMs in the shallow embedding completion task, differed by open-weight models' decoding temperature. The performance of human participants and proprietary post-trained LMs are the same in these two figures. (The bars represent mean accuracy across model and condition; dots represent the per-preamble average mean; error bars are 95\% bootstrapped confidence interval.)}
    \label{fig:s_llm_shallow_gen}
\end{figure}

Although there is no main effect of temperature (Tables~\ref{tab:s_stats_lm_shallow_gen} \& ~\ref{tab:s_emm_combination_flm_2con_temp}), GPT OSS did benefit significantly from a lower temperature (Table~\ref{tab:s_stats_lm_shallow_gen}), and we therefore selected temperature 0.1 to report in the main article Figure~\ref{fig:f3_generation}.
Results using temperature 1.0 are qualitatively similar (\textbf{Figure~\ref{fig:s_llm_shallow_gen}}).

\begin{table}[H]
\centering
\caption{Fixed effects for Temperature $\times$ Model in the post-trained LM shallow embedding generation task}
\begin{tabular}{lrrrr}
\toprule
 & Estimate & Std. Error & $z$ & $p$ \\
\midrule
(Intercept)                  & 1.332  & 0.597 & 2.230  & 0.026   \\
model: gptoss                & -3.707 & 0.564 & -6.571 & 4.99e$-$11 \\
model: qwen3.5                & 0.129  & 0.509 & 0.254  & 0.799     \\
temp: 0.1                    & -0.481 & 0.493 & -0.976 & 0.329       \\
model: gptoss $\times$ temp: 0.1  & 2.663  & 0.708 & 3.760  & $<$0.001\\
model: qwen3.5 $\times$ temp: 0.1 & 0.105  & 0.702 & 0.149  & 0.882         \\
\bottomrule
\end{tabular}
\label{tab:s_stats_lm_shallow_gen}
\end{table}

\begin{table}[H]
\centering
\caption{Estimated marginal means (predicted probability) for each temperature averaged over post-trained LMs}
\label{tab:s_emm_combination_flm_2con_temp}
\begin{tabular}{lrrrr}
\toprule
Combination & Probability & SE & 95\% CI Lower & 95\% CI Upper \\
\midrule
Temp 0.1     & 0.641 & 0.118 & 0.396 & 0.830 \\
Temp 1.0     & 0.535 & 0.128 & 0.296 & 0.759 \\
\bottomrule
\end{tabular}
\vspace{2pt}
\footnotesize Estimates are back-transformed from the logit scale.
\end{table}

To test whether post-trained LMs outperformed human participants in the four conditions, we combined shallow generation data from humans and post-trained LMs (with temperature = 0.1 for open-weights models) and ran a mixed-effects logistic regression. The dependent variable was the binary accuracy label and the fixed effects were the dummy-coded \textit{agent} variable (reference level = human, other levels include `open' and `proprietary' models), the embedding condition variable (reference level = subject RC, with the other three levels), and their interaction terms. The random effects included a random intercept by preamble item. Tables~\ref{tab:s_stats__human_condition_shallow_gen} and ~\ref{tab:s_flm_humans_shallow_contrasts_emmeans} show the detailed results.

\begin{quote}
    correct $\sim$ agent * condition + (1 $|$ preamble item)
\end{quote}

\begin{table}[H]
\centering
\caption{Summary statistics from MELR model comparing post-trained LMs and humans in the shallow embedding completion task. (Open-weight LMs with temperature 0.1)}
\begin{tabular}{lrrrr}
\toprule
 & Estimate & Std. Error & $z$ value & $p$-value \\
\midrule
(Intercept)                                    & 1.945  & 0.068 & 28.600  & $<$ 2e$-$16  \\
model: open                                & 0.136 & 0.437 & 0.312  & 0.755            \\
model: proprietary                         & 0.454  & 0.604 & 0.752   & 0.452            \\
cond: object RC                           & $-$0.301 & 0.092 & $-$3.269  & 0.001   \\
cond: Depth 2 inanimate                   & $-$2.981 & 0.087 & $-$34.372 & $<$ 2e$-$16\\
cond: Depth 2 animate                     & $-$3.336 & 0.090 & $-$37.270 & $<$ 2e$-$16\\
model: open $\times$ cond: object RC        & 0.301  & 0.617 & 0.487   & 0.626            \\
model: proprietary $\times$ cond: object RC & 1.459  & 1.157 & 1.261   & 0.207            \\
model: open $\times$ cond: Depth 2 inanimate         & 1.276  & 0.520 & 2.453   & 0.014\\
model: proprietary $\times$ cond: Depth 2 inanimate  & 2.664  & 0.809 & 3.292   & 0.001   \\
model: open $\times$ cond: Depth 2 animate           & $-$2.005 & 0.846 & $-$2.371  & 0.018            \\
model: proprietary $\times$ cond: Depth 2 animate    & 2.763  & 0.778 & 3.555   & 0.0003\\
\bottomrule
\end{tabular}
\label{tab:s_stats__human_condition_shallow_gen}
\end{table}

\begin{table}[H]
\centering
\caption{Pairwise contrasts by condition between human participants and two types of post-trained LMs in the shallow embedding completion task. (Open-weight LMs with temperature 0.1)}
\begin{tabular}{llrrrr}
\toprule
Condition & Contrast & Estimate & SE & $z$ & $p$ \\
\midrule
\multirow{3}{*}{Depth 1 subject RC}
 & human -- open        & $-$0.136 & 0.437 & $-$0.312 & 0.948 \\
 & human -- proprietary & $-$0.454 & 0.604 & $-$0.752 & 0.733 \\
 & open -- proprietary  & $-$0.318 & 0.741 & $-$0.429 & 0.904 \\
\midrule
\multirow{3}{*}{Depth 1 object RC}
 & human -- open        & $-$0.437 & 0.436 & $-$1.002 & 0.576 \\
 & human -- proprietary & $-$1.913 & 0.998 & $-$1.917 & 0.134 \\
 & open -- proprietary  & $-$1.476 & 1.090 & $-$1.360 & 0.362 \\
\midrule
\multirow{3}{*}{Depth 2 inanimate}
 & human -- open        & $-$1.412 & 0.281 & $-$5.019 & $<0.0001$ \\
 & human -- proprietary & $-$3.118 & 0.534 & $-$5.836 & $<0.0001$ \\
 & open -- proprietary  & $-$1.706 & 0.600 & $-$2.844 & 0.012 \\
\midrule
\multirow{3}{*}{Depth 2 animate}
 & human -- open        &  1.869 & 0.724 &  2.583 & 0.027 \\
 & human -- proprietary & $-$3.217 & 0.486 & $-$6.618 & $<0.0001$ \\
 & open -- proprietary  & $-$5.086 & 0.869 & $-$5.853 & $<0.0001$ \\
\bottomrule
\end{tabular}
\label{tab:s_flm_humans_shallow_contrasts_emmeans}
\end{table}

% --------------------- NEW SECTION -----------------------------
\newpage
\section{Deep embedding completion task (humans \& LMs)} \label{sec:s_deep_generation}

\subsection{Human experiment} \label{sec:s_deep_generation_human}

\textbf{Participants} 

A total of 88 self-reported native English speakers (recruited on \url{Prolific.com}) participated in the experiment. We only analyzed data from participants that self-reported as native English speakers who were born in the U.S., and whose success rate for the attention check filter (see below) was above 75\%. After applying these quality controls, 50 participants contributed to the final analysis.

\textbf{Experiment instruction}

After signing the consent form and answering simple demographic questions, participants were shown the task instruction, and examples, before the critical experiment. The instruction was as follows:

\begin{quote}

    \textbf{Experiment Goal: Test the boundary of English}
    
    In this experiment, you will be given the beginning part of a sentence. Please observe the patterns in the preamble, use your knowledge of English grammar to finish the sentence from where it left off. You will create sentences with many nested relative clauses.
    
    Do not change the provided preamble or retype the preamble.
    
\end{quote}

The 5-shot examples are as follows. The false completion examples included both incorrect meaning and incorrect number of verbs, with the hope that participants could grasp the nuances of errors and improve their completion strategies accordingly.

\begin{quote}
    Preamble 1: The girl...
    
    Correct completion: opened the door.
    
    Preamble 2: The girl that the boy...
    
    Correct completion: liked opened the door.
    
    Incorrect completion: opened liked the door. (incorrect meaning)
    
    Incorrect completion: opened the door. (incorrect completion)
    
    Preamble 3: The girl that the boy that the teacher...
    
    Correct completion: greeted liked opened the door.
    
    Incorrect completion: cooked mailed opened the door. (incorrect meaning)
    
    Incorrect completion: liked opened the door. (incorrect completion)
    
    Preamble 4: The girl that the boy that the teacher that the principal...
    
    Correct completion: hired greeted liked opened the door.
    
    Incorrect completion: greeted liked opened the door. (incorrect completion)
    
    Incorrect completion: liked opened the door. (incorrect completion)
    
    Preamble 5: The girl that the boy that the teacher that the principal that the school...
    
    Correct completion: respected hired greeted liked opened the door.
    
    Incorrect completion: greeted liked opened the door. (incorrect completion)
    
    Incorrect completion: liked opened the door. (incorrect completion)
    
\end{quote}

After the examples, two practice trials guided participants step by step through the logic of completing deep recursions.

\subsection{Post-trained LM deep embedding completion task} \label{sec:s_deep_generation_flm}

The same set of post-trained LMs in the shallow generation task were used in the deep generation task. Each post-trained LM completed a total of 650 preambles with each preamble completed three times. As above, the open-weight models were tested with two temperatures (0.1 vs. 1.0).

We tried two prompt instruction designs. One followed the human experiment and inserted 5-shot examples, as follows:

\begin{quote}
    
    Experiment: You must complete each provided sentence in a grammatical and semantically plausible way, with nothing more than the provided sentence's completion. Do not change the provided preamble or retype the preamble.
    
    ---------------
    
    Now let's look at some examples.
    
    Preamble 1: The girl...
    
    Correct completion: opened the door.
    
    Preamble 2: The girl that the boy...
    
    Correct completion: liked opened the door.
    
    Incorrect completion: opened liked the door. (incorrect meaning)
    
    Incorrect completion: opened the door. (incorrect completion)
    
    Preamble 3: The girl that the boy that the teacher...
    
    Correct completion: greeted liked opened the door.
    
    Incorrect completion: cooked mailed opened the door. (incorrect meaning)
    
    Incorrect completion: liked opened the door. (incorrect completion)
    
    Preamble 4: The girl that the boy that the teacher that the principal...
    
    Correct completion: hired greeted liked opened the door.
    
    Incorrect completion: greeted liked opened the door. (incorrect completion)
    
    Incorrect completion: liked opened the door. (incorrect completion)
    
    Preamble 5: The girl that the boy that the teacher that the principal that the school...
    
    Correct completion: respected hired greeted liked opened the door.
    
    Incorrect completion: greeted liked opened the door. (incorrect completion)
    
    Incorrect completion: liked opened the door. (incorrect completion)
    
    ---------------
    
    Output a singular correct completion for the provided sentence; don't output multiple completions. Now the actual experiment starts.
\end{quote}

The other was the simple ``declarative'' instruction.

\begin{quote}
     You must complete each provided sentence in a grammatical and semantically plausible way, with nothing more than the sentence completion. Do not change the provided preamble or retype the preamble.
\end{quote}

\subsection{Statistical Results} \label{sec:s_deep_gen_stats}

For post-trained LMs, we ran two logistic mixed-effects models via \textit{lme4} in R to pick the best performing configuration among prompt and temperature variation. The first model predicted completion accuracy with the main effects of instruction type (reference level = declarative), embedding depth (uncentered numeric value), and their interactions. The random effects included a random intercept by \textit{participant}, where \textit{participant} was operationalized as the cross between the model's type (e.g., GPT-OSS, Gemini 3) and temperature setting (if applicable). The model structure was as follows:

\begin{quote}
    correct $\sim$ instruction * depth + (1 $|$ participant)
\end{quote}

\begin{figure}[htbp]
    \centering
    \includegraphics[width=0.75\linewidth]{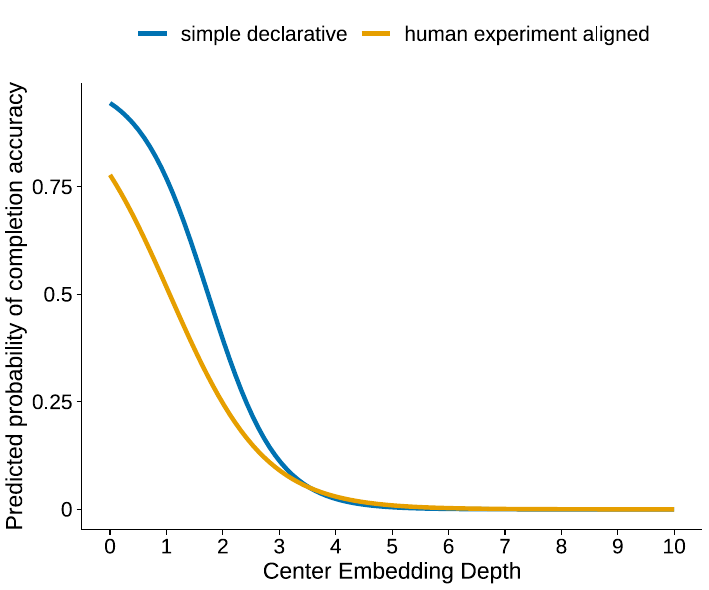}
    \caption{The predicted completion accuracy for post-trained LMs on the incremental completion of deep center-embeddings, under two prompts; ``simple declarative'' refers to the instructional prompts without few-shot examples and ``human experiment aligned'' refers to the prompt that is almost identical to the instructions in the human experiment.}
    \label{fig:s_predicted_trajectory_for_promptEffect_FLM_deepGen}
\end{figure}

Table~\ref{tab:s_stats_flm_deep_gen_choose_prompt} shows that while the human-experiment aligned multi-shot design was in general less effective, the difference between prompt design shrank in deeper depths, since both prompts failed to elicit accuracies materially greater than 0. See Figure~\ref{fig:s_predicted_trajectory_for_promptEffect_FLM_deepGen} for the predicted performance trajectory under the two prompts.
We therefore selected the declarative prompt to report in the main article.

\begin{table}[htbp]
\centering
\caption{Statistical result for choosing the better performing prompt design on generating deep recursion sentences by LMs}
\label{tab:s_stats_flm_deep_gen_choose_prompt}
\begin{tabular}{lrrrr}
\toprule
 & Estimate & Std. Error & $z$ & $p$ \\
\midrule
(Intercept)                  & 2.838  & 0.275 & 10.30  & $<$ 2e$-$16 \\
Prompt (human exp)            & $-$1.585 & 0.068 & $-$23.41 & $<$ 2e$-$16 \\
Depth                        & $-$1.632 & 0.031 & $-$53.23 & $<$ 2e$-$16 \\
Prompt (human exp) $\times$ Depth & 0.448  & 0.038 & 11.83 & $<$ 2e$-$16 \\
\bottomrule
\end{tabular}
\end{table}

We then turned to open-weight models to select the better performing temperature setting. We added temperature as the main effect (reference level = 1.0) and its interaction with the main effects of instruction type as well as embedding depth. The random structure included random intercepts by participant as operationalized above. The model structure is as follows:

\begin{quote}
    accurate $\sim$ instruction * depth * temperature +  (1 $|$ participant)
\end{quote}

\begin{figure}[htbp]
    \centering
    \includegraphics[width=0.85\linewidth]{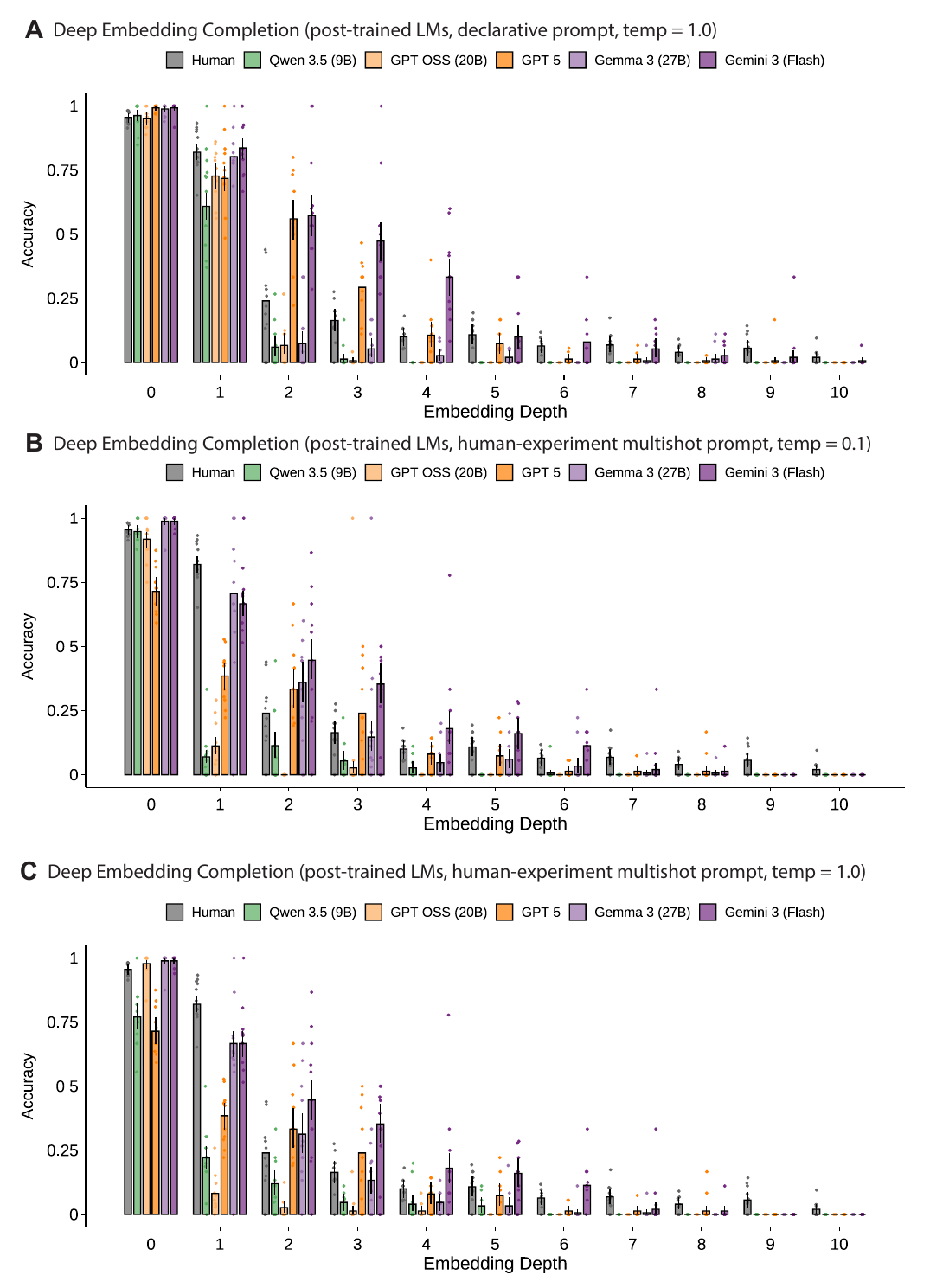}
    \caption{\textbf{A-C.} Deep embedding completion accuracy rates across prompt designs and open-weight temperatures. The setup with open-weight models' temperature at 0.1 under the declarative prompt is in Figure~\ref{fig:f3_generation}D. Qualitatively, post-trained LMs converged with humans in deeper embeddings and this pattern was not subject to prompt or temperature manipulation. (Bars represent average completion accuracy per condition; error bars are 95\% bootstrapped confidence intervals; individual dots represent average accuracy per group of semantic theme out of 10 binned groups.) }
    \label{fig:s_flm_human_deep_generation_across_prompt_temp}
\end{figure}

Table~\ref{tab:s_stats_flm_deep_choose_temperature} shows the full statistical results. At Depth 0, open-weight models at decoding temperature 0.1 outperformed the baseline 1.0 setup ($\beta$ = 1.51, $z$ = 7.03, $p$ = 2.11e$-$12) but this advantage shrank as embeddings got deeper ($\beta$ = $-$0.82, $z$ = $-$5.12, $p$ = 3.04e$-$07). To keep the temperature choice consistent with the previous task, we chose temperature 0.1 for open-weight models. Figure~\ref{fig:s_flm_human_deep_generation_across_prompt_temp} shows the deep completion results in all configurations, together with Figure~\ref{fig:f3_generation}D, suggesting that the human-like performance decline at deep embedding depths was consistent throughout all configurations.

\begin{table}[htbp]
\centering
\caption{MELR statistical result for choosing the decoding temperature of open-weight models on generating deep recursion sentences}
\label{tab:s_stats_flm_deep_choose_temperature}
\begin{tabular}{lrrrr}
\toprule
 & Estimate & Std. Error & $z$ & $p$ \\
\midrule
(Intercept)                                        & 3.461  & 0.410 & 8.443   & $<$ 2e$-$16 \\
Prompt (human exp)                                  & $-$2.019 & 0.144 & $-$14.028 & $<$ 2e$-$16 \\
Temperature (0.1)                                  & 1.514  & 0.215 & 7.027   & 2.11e$-$12 \\
Depth                                              & $-$2.602 & 0.095 & $-$27.361 & $<$ 2e$-$16 \\
Prompt (human exp) $\times$ Temperature (0.1)        & $-$1.473 & 0.239 & $-$6.161  & 7.21e$-$10 \\
Prompt (human exp) $\times$ Depth                    & 0.978  & 0.110 & 8.854   & $<$ 2e$-$16 \\
Temperature (0.1) $\times$ Depth                    & $-$0.819 & 0.160 & $-$5.121  & 3.04e$-$07 \\
Prompt (human exp) $\times$ Temperature (0.1) $\times$ Depth & 0.808  & 0.180 & 4.496   & 6.94e$-$06 \\
\bottomrule
\end{tabular}
\vspace{4pt}
\end{table}

After choosing the configuration (0.1 temperature for open-weight models under the simple declarative prompt), we compared humans with post-trained LMs in their completion accuracy. We used a mixed-effect logistic regression model (\textit{lme4} package in R) where the dependent variable was the binary accuracy label (0 or 1). The fixed effects included a dummy-coded \textit{agent} variable that distinguished human participants from LMs (open-weight and proprietary LMs coded as separate levels), the embedding depth variable encoded as four levels according to our theoretical interest ([0--1], [2--4], [5--7], [8--10]), and their interaction term. The random effects included random intercepts by semantic topic and by participant, operationalized as the unique Prolific identifier (human participants) or the unique combination of LM-Temperature-Seed (LM ``participants''). The model structure ws as follows and the statistical result is in Table~\ref{tab:s_model_stats_deepGen_humanllm}. The pairwise contrast generated by the \textit{emmeans} package is in Table~\ref{tab:s_pairwise_contrasts_depthBi}.

\begin{quote}
    correct $\sim$ 
    agent * depth + (1$|$topic) + (1$|$participant)
\end{quote}

\begin{table}[htbp]
\centering
\caption{Statistical comparisons between humans and post-trained LMs in the deep embedding completion task (temperature = 0.1 for open-weight LMs, under the simple declarative instruction)}
\label{tab:s_model_stats_deepGen_humanllm}
\begin{tabular}{lrrrr}
\toprule
 & Estimate & Std. Error & $z$ & $p$ \\
\midrule
(Intercept)                                  &  2.879 & 0.255 &  11.273 & $< 2 \times 10^{-16}$ \\
Open-weight model                            & $-$0.757 & 0.495 & $-$1.530 & 0.126 \\
Proprietary model                            & $-$0.576 & 0.633 & $-$0.910 & 0.363 \\
Depth 2--4                                   & $-$5.302 & 0.207 & $-$25.615 & $< 2 \times 10^{-16}$ \\
Depth 5--7                                   & $-$6.708 & 0.258 & $-$25.976 & $< 2 \times 10^{-16}$ \\
Depth 8--10                                  & $-$7.851 & 0.313 & $-$25.049 & $< 2 \times 10^{-16}$ \\
Open-weight model $\times$ Depth 2--4         & $-$1.128 & 0.275 & $-$4.104 & $4.06 \times 10^{-5}$ \\
Proprietary model $\times$ Depth 2--4         &  2.417 & 0.233 &  10.366 & $< 2 \times 10^{-16}$ \\
Open-weight model $\times$ Depth 5--7         & $-$2.428 & 0.665 & $-$3.651 & $2.61 \times 10^{-4}$ \\
Proprietary model $\times$ Depth 5--7         &  1.156 & 0.308 &   3.751 & $1.76 \times 10^{-4}$ \\
Open-weight model $\times$ Depth 8--10        & $-$8.652 & 24.458 & $-$0.354 & 0.724 \\
Proprietary model $\times$ Depth 8--10        &  0.561 & 0.460 &   1.218 & 0.223 \\
\bottomrule
\end{tabular}
\vspace{4pt}
\end{table}

\begin{table}[htbp]
\centering
\caption{Pairwise contrasts between humans, open-weight models, and proprietary models by depth condition in the deep embedding completion task}
\label{tab:s_pairwise_contrasts_depthBi}
\begin{tabular}{llrrrr}
\toprule
Depth condition & Contrast & Estimate & SE & $z$ & $p$ \\
\midrule
\multirow{3}{*}{Depth 0--1}
 & human -- open         &  0.7569 & 0.495 &  1.530 & 0.2767 \\
 & human -- proprietary  &  0.5755 & 0.633 &  0.910 & 0.6340 \\
 & open -- proprietary   & $-$0.1814 & 0.732 & $-$0.248 & 0.9667 \\
\midrule
\multirow{3}{*}{Depth 2--4}
 & human -- open         &  1.8845 & 0.510 &  3.692 & 0.0007 \\
 & human -- proprietary  & $-$1.8413 & 0.634 & $-$2.903 & 0.0103 \\
 & open -- proprietary   & $-$3.7258 & 0.736 & $-$5.059 & $<0.0001$ \\
\midrule
\multirow{3}{*}{Depth 5--7}
 & human -- open         &  3.1844 & 0.791 &  4.025 & 0.0002 \\
 & human -- proprietary  & $-$0.5803 & 0.663 & $-$0.876 & 0.6558 \\
 & open -- proprietary   & $-$3.7647 & 0.952 & $-$3.956 & 0.0002 \\
\midrule
\multirow{3}{*}{Depth 8--10}
 & human -- open         &  9.4086 & 24.500 &  0.385 & 0.9217 \\
 & human -- proprietary  &  0.0149 & 0.745 &  0.020 & 0.9998 \\
 & open -- proprietary   & $-$9.3937 & 24.500 & $-$0.384 & 0.9220 \\
\bottomrule
\end{tabular}
\end{table}

\begin{figure}[htbp]
    \centering
    \includegraphics[width=0.85\linewidth]{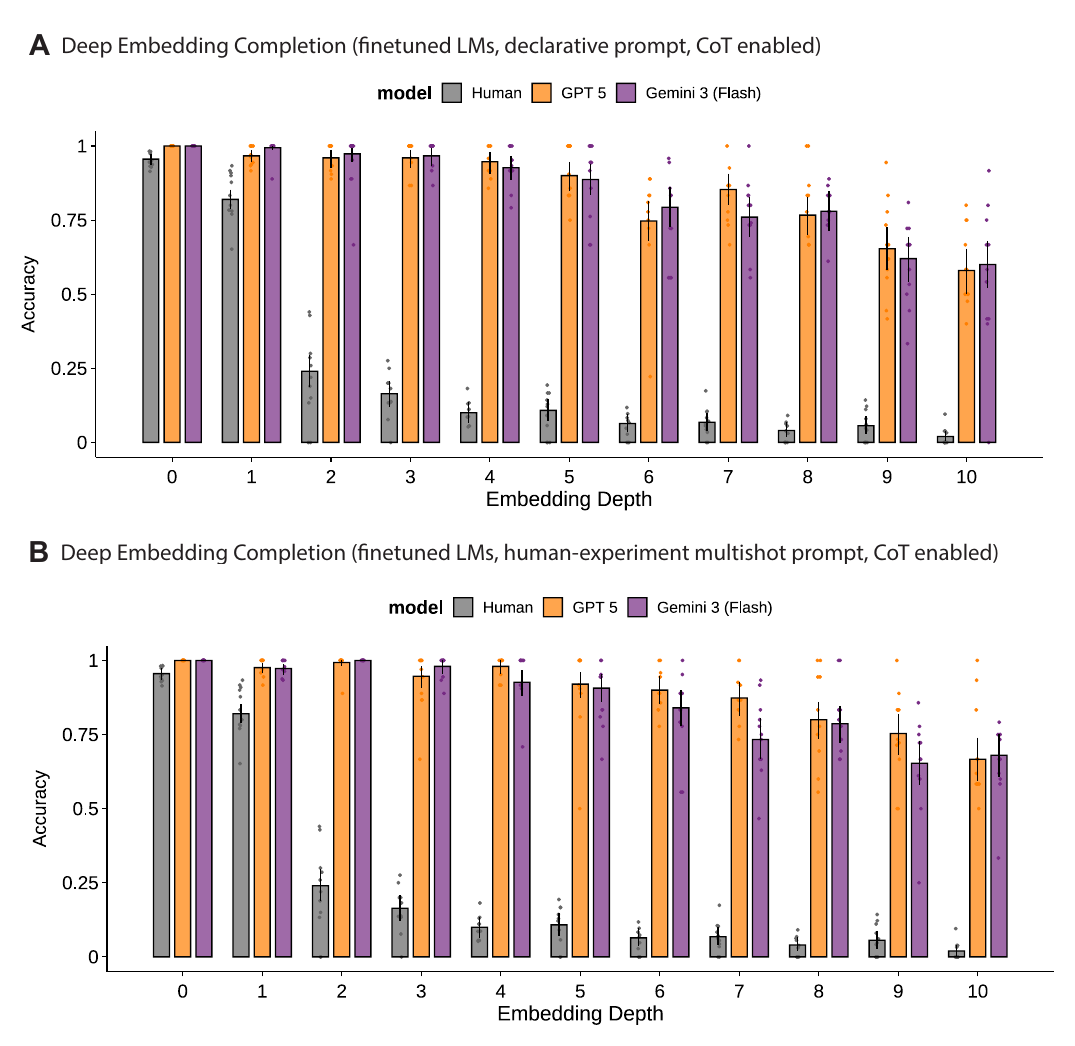}
    \caption{\textbf{A \& B.} Accuracy in the deep embedding completion accuracy rates across prompt designs with reasoning (\textit{chain-of-thought}, CoT) enabled. Reasoning-enabled proprietary post-trained LMs significantly surpassed human participants in the deeper embedding depths (Bars represent average completion accuracy per condition; error bars are 95\% bootstrapped confidence intervals; individual dots represent average accuracy per group of semantic theme out of 10 binned groups.)}
    \label{fig:s_flm_human_deep_generation_thinking}
\end{figure}

Figure~\ref{fig:s_flm_human_deep_generation_thinking} shows substantial performance gains in proprietary LMs on the deep embedding completion task in an ``offline'' setting (with reasoning enabled).

\subsection{Manual seed analysis} \label{sec:s_manual_seed_analysis}

To verify Claude Sonnet 4's annotation quality, we conducted a seed analysis by randomly extracting 10 samples for each recursion depth from Gemini 3's generations in both thinking and minimal thinking modes and manually labeled those generations without knowing Claude Sonnet 4's annotations. We chose Gemini 3's performance as the checking focus because Gemini 3 (thinking) and Gemini 3 (minimal thinking) represented the best and the typical performing models in generating deep embeddings. A successful scorer should not only detect cases where missed verbs made detection easier but also detect subtler differences where a wrong verb choice made one clause semantically plausible.

Out of 200 samples, 183 (91\%) were correct under our manual analysis. Two instances should be True but Claude Sonnet 4 assigned False due to an error in our \textit{post hoc} parsing algorithm---upon noticing this error, we revised the parsing algorithm, regenerated all scorer labels again, and reported them as the final result. 11 cases were labeled as True by the human annotator and False by Claude Sonnet 4 because of different criteria for semantic plausibility: the human annotator could find a plausible interpretation for some clauses with unusual predicate-argument structure that were judged incorrect by Claude (such as \textit{The research resolved the solution}, \textit{The leaf hid the insect}, \textit{The cake poisoned the chef}). Claude's judgments in these cases were supported by sound argumentation in its reasoning traces; it just happened to disagree with the human annotators' final judgments. The final two cases of misalignment resulted from human annotators accepting an intransitive extension of an ordinarily transitive verb. For example, in (\ref{ex:seed_analysis_ex}), the human annotator chose True because it makes sense to say \textit{The audience cheered}, but Claude Sonnet 4 chose False because \textit{cheered} lacked a direct object.

\begin{exe} 
    \ex The audience that the mascot that the child that the gift that the customer that the merchandise that the store that the crowd visited sold attracted bought delighted hugged entertained \textbf{cheered}. \label{ex:seed_analysis_ex}
\end{exe}

Thus, in general, we found Claude Sonnet 4's scores to be overwhelmingly sound, even in cases where they disagreed with expert judgments in our manual seed study.

% -------------- NEW SESSION -----------------
\newpage
\section{Implicit verb agreement task} \label{sec:s_implicit_verb_agreement}

\subsection{Human experiment}

The instruction of the human experiment was as follows:

\begin{quote}
    Experiment Goal: Test the boundary of English
    
    In this experiment, you will be given the beginning part of a sentence. Please observe the patterns in the preamble, use your knowledge of English grammar to choose the immediate continuation from where it left off. There are many correct answers and we will only pay the participants who complete more than 75\% of the trials correctly.
\end{quote}

\subsection{Tokenization and subsampling of LMs}

Because we removed test items in which the two verb choices had different numbers of tokens for a given LM, the sample sizes differed by LM.
The sample size by LM after filtering for tokenization is given in \textbf{Table~\ref{tab:s_agreement_lm_tokenizer_results}}.

\begin{table}[htbp]
\centering
\caption{Model parameters and sample sizes across conditions for the agreement task}
\label{tab:s_agreement_lm_tokenizer_results}
\begin{tabular}{llr}
\toprule
Model & Parameters & Sample size (all conditions) \\
\midrule
GPT 2 Small  & 124M & 13,137 \\
GPT 2 Medium & 355M & 13,137  \\
GPT 2 Large  & 774M & 13,137  \\
GPT 2 XL     & 1.5B & 13,137  \\
Llama 2     & 13B  & 5,289 \\
Llama 2     & 70B  & 5,289 \\
Llama 3     & 8B   & 13,329 \\
Llama 3     & 70B  & 13,329 \\
OLMo 2      & 32B  & 13,329 \\
GPT2 OSS    & 20B  & 13,884 \\
Qwen 3.5    & 9B  & 13,329 \\
Gemma 3    & 27B  & 15,771 \\
\bottomrule
\end{tabular}
\end{table}

\subsection{Statistical analyses} \label{sec:s_implicit_verb_stats}

To compare model performance on the critical random plurality condition, we ran a logistic mixed-effects model with the following structure. The 12 LMs were entered as a categorical main effect (\textit{model}) along with main effects and interactions for the total embedding \textit{depth} and the evaluation \textit{position} (embedding depth of the evaluated verb). The random effects included a random intercept by semantic topic. There were 48,699 data points in total for this model.

\begin{quote}
    correct $\sim$ model * depth * position + (1 $|$ topic)
\end{quote}

Using \textit{emmeans}, we found that Gemma 3 showed the highest estimated accuracy (59.0\%), closely followed by OLMo 2 (58.8\%), with confidence intervals for these two overlapping substantially (Table~\ref{tab:s_emmeans_subject_verb_agreement_compare_lms}). Accuracy then decreased gradually across the remaining models, from Llama 3 70B (56.5\%) down to GPT2 medium (49.1\%, CI crossing 0.5). Most models clustered in the 53–56\% range, with overlapping confidence intervals suggesting that many pairwise differences may not be significant.

\begin{table}[H]
\centering
\caption{Estimated marginal means of accuracy in the subject-verb agreement task by model in the critical random plurality condition (output from \textit{emmeans}; `prob' represents the back-transformed logit scale and estimated probability of accuracy)}
\begin{tabular}{lccccc}
\hline
Model & prob & SE & asymp.LCL & asymp.UCL \\
\hline
Gemma 3                      & 0.590 & 0.010 & 0.571 & 0.608 \\
OLMo 2 32B      & 0.588 & 0.010  & 0.567 & 0.608 \\
Llama 3 70B  & 0.565 & 0.010  & 0.544 & 0.585 \\
GPT 2 L                  & 0.561 & 0.010  & 0.540 & 0.581 \\
GPT 2 XL     & 0.561 & 0.010  & 0.540 & 0.581 \\
Qwen 3.5 9B                & 0.553 & 0.010  & 0.532 & 0.573 \\
Llama 3 8B   & 0.541 & 0.010  & 0.520 & 0.561 \\
Llama 2 70B    & 0.538 & 0.015  & 0.508 & 0.568 \\
GPT OSS 20B                & 0.538 & 0.010  & 0.518 & 0.558 \\
GPT 2 S       & 0.533 & 0.011  & 0.513 & 0.554 \\
Llama 2 13B    & 0.529 & 0.015  & 0.498 & 0.558 \\
GPT 2 M & 0.491 & 0.011  & 0.470 & 0.511 \\
\hline
\end{tabular}
\label{tab:s_emmeans_subject_verb_agreement_compare_lms}
\end{table}

We selected Gemma 3 as the best-performing LM to compare with humans and ran another logistic mixed-effects models with the following structure, which lacks interaction terms among the main effects due to convergence issues (there were only 7,988 data points for this comparison).
The dependent variable was the binary accuracy for an item (0 or 1), with a binary categorical predictor for \textit{agent} (human: 0; Gemma 3: 1), a numerical predictor for total embedding depth, and a numerical predictor for the evaluation \textit{position}, with a random intercept by semantic \textit{topic}.
Table~\ref{tab:s_loglm_human_gemma3_sva} shows that Gemma 3 fell short of humans in this agreement task.

\begin{quote}
    correct $\sim$ agent + depth + position + (1 $|$ topic)
\end{quote}

\begin{table}[H]
\centering
\caption{Fixed effects for human-LM comparison considering embedding depth and evaluation position (Gemma 3 was selected as the LM candidate) from MERL model.}
\begin{tabular}{lcccc}
\toprule
 & Estimate & Std. Error & $z$ value & $\Pr(>|z|)$ \\
\midrule
(Intercept)      & 1.323  & 0.078 & 16.877 & $<$2e$-$16 \\
Gemma 3     & $-$0.294 & 0.050 & $-$5.859 & 4.64e$-$09 \\
depth            & $-$0.103 & 0.011 & $-$9.697 & $<$2e$-$16 \\
verb position & 0.030  & 0.010 & 3.021  & 0.003 \\
\bottomrule
\end{tabular}
\label{tab:s_loglm_human_gemma3_sva}
\end{table}

\subsection{Few-shot learning} \label{sec:s_implicit_verb_8shot}
\begin{figure}[htbp]
    \centering
    \includegraphics[width=0.8\linewidth]{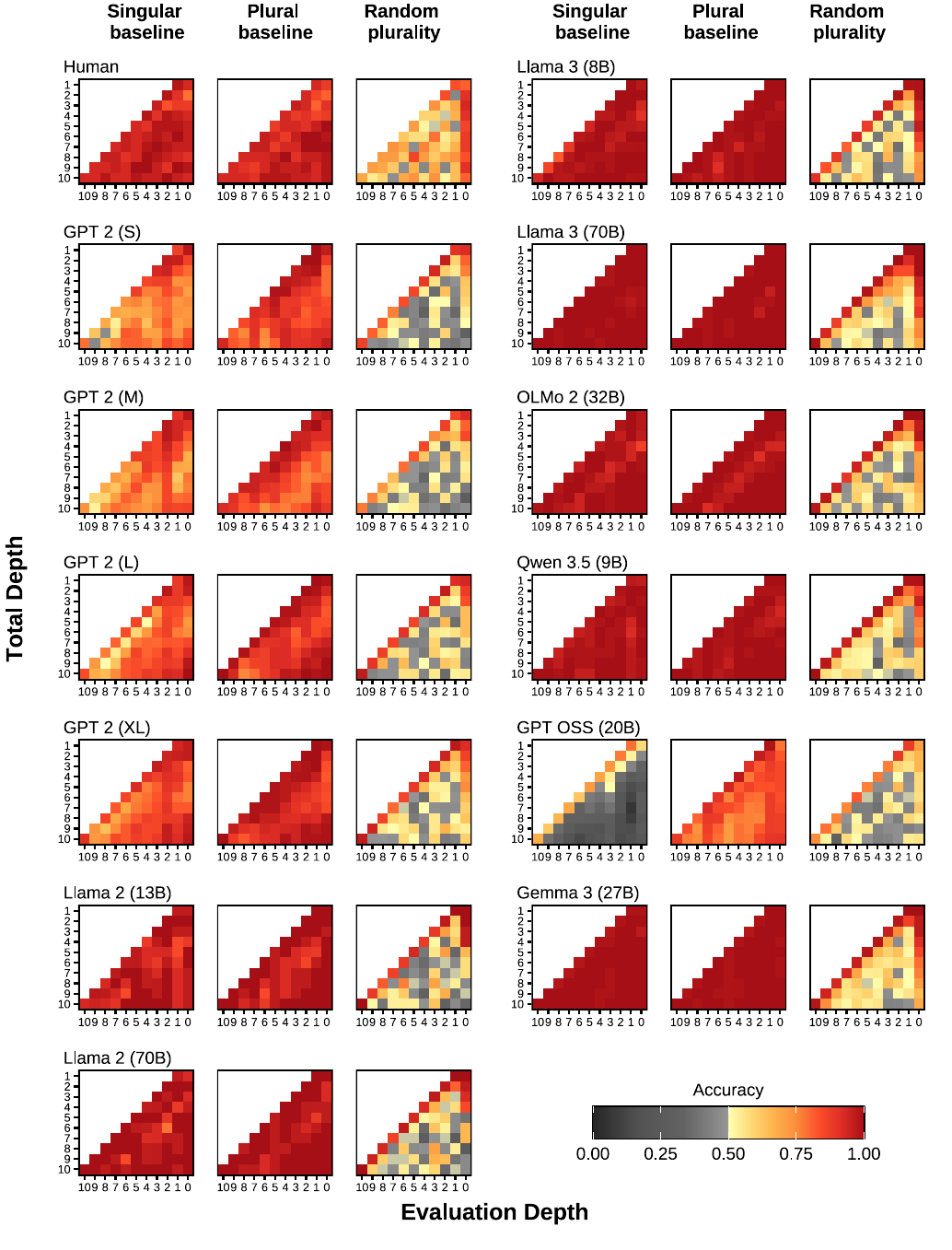}
    \caption{Accuracy map for the subject-verb agreement task between humans and LMs. Prior to the LM preamble, 8 examples with relative clauses were prepended. The human result is the same as Figure~\ref{fig:f4_implicit_agreement_surprisal}. The $x$ axis is the evaluation depth for the continuing verb, from the innermost and deepest depth (10) to the outermost depth (0, the main verb). The $y$ axis is the minimal number of center-embeddings indicated by the number of NPs in the preamble minus one. Preamble patterns refer to the singular vs.\ plural forms of the NPs in the preamble. The NPs in baseline conditions had the same plurality. The NPs in random plurality condition had randomly assigned plurality.}
    \label{fig:s_agreement_8shot}
\end{figure}

To test whether few-shot learning helps with LMs' performance in the subject-verb agreement task, we added 8 sentences with the relative clause structure before each preamble to LMs. These eight shots were taken directly from \textcite{Lampinen2024-pm} so that we could directly test whether the multishot design elicits better recursion ability. Figure~\ref{fig:s_agreement_8shot} shows that apart from GPT OSS, all the other LMs experienced increased accuracy rates across the three experimental conditions. Table~\ref{tab:s_emmeans_lm_sva_8shot} shows that Llama 3 70B and Gemma 3 are the top 2 LMs.
A subsequent logistic regression model comparing these two LMs showed no significant difference in the accuracy of the critical condition (Table~\ref{tab:s_loglm_gemmallamahuman_sva_8shot}).

\begin{quote}
The scientist researches neuroscience. 

The computer that the children build is fancy. 

The doctors that the bicyclists by the tree visit are old. 

The dancer that the choreographers talk to is talented. 

The chairs that the professor buys are uncomfortable. 

The dogs eat meat. 

The magician that the journalist interviews is mysterious. 

The singers that the violinist accompanies are popular.  
\end{quote}

\begin{table}[H]
\centering
\caption{Estimated marginal means of accuracy of each LM on the subject-verb agreement task with 8-shot examples prior to the preamble}
\begin{tabular}{lcccc}
\toprule
Model & prob & SE & asymp.LCL & asymp.UCL \\
\midrule
Llama 3 70B  & 0.689 & 0.010 & 0.669 & 0.707 \\
Gemma 3                      & 0.668 & 0.009 & 0.650 & 0.686 \\
Qwen 3.5 9B                & 0.650 & 0.010 & 0.630 & 0.670 \\
OLMo 2 32B      & 0.636 & 0.010 & 0.616 & 0.655 \\
Llama 3 8B   & 0.618 & 0.010 & 0.598 & 0.638 \\
GPT 2 XL     & 0.601 & 0.010 & 0.581 & 0.621 \\
Llama 2 70B    & 0.594 & 0.015 & 0.563 & 0.624 \\
GPT 2 L                  & 0.593 & 0.010 & 0.572 & 0.613 \\
Llama 2 13B    & 0.578 & 0.015 & 0.548 & 0.607 \\
GPT OSS 20B                & 0.557 & 0.010 & 0.537 & 0.577 \\
GPT 2 S       & 0.553 & 0.011 & 0.532 & 0.573 \\
GPT 2 M & 0.545 & 0.011 & 0.524 & 0.566 \\
\bottomrule
\end{tabular}
\label{tab:s_emmeans_lm_sva_8shot}
\end{table}

We selected Gemma 3 and Llama 3 (70B) as LM candidates to compare with humans. Running a mixed-effects logistic regression model in the following structure, we found that, as shown in Table~\ref{tab:s_loglm_gemmallamahuman_sva_8shot}, both LMs performed on par with humans.
Critically, neither the zero-shot nor the 8-shot evaluation conditions revealed gains relative to humans in subject-verb agreement ability for (less WM-constrained) LMs, contrary to the predictions of the memory account.

\begin{quote}
    correct $\sim$ agent + depth + position + (1 $|$ topic)
\end{quote}

\begin{table}[htbp]
\centering
\caption{Fixed effects from the generalized linear mixed-effects model to predict subject-verb agreement accuracy based on model type, embedding depth, and verb evaluation position.}
\begin{tabular}{lcccc}
\toprule
 & Estimate & Std. Error & $z$ value & $\Pr(>|z|)$ \\
\midrule
(Intercept) & 1.901  & 0.074 & 25.637 & $<$ .0001 \\
Gemma 3 & 0.026  & 0.052 & 0.509  & 0.611 \\
Llama 3 70B & 0.092  & 0.054 & 1.712  & 0.087  \\
depth & -0.197 & 0.009 & -21.517 & $<$ .0001 \\
verb position & 0.056  & 0.008 & 6.980  & $<$ .0001 \\
\bottomrule
\end{tabular}
\label{tab:s_loglm_gemmallamahuman_sva_8shot}
\end{table}

\newpage
\section{Finetuning GPT-2 on center-embedded sentences} \label{sec:s_finetune_gpt2_big_section}

\subsection{Generating the finetuning dataset}

We generated 10,000 finetuning sentences with varying recursion depth from one to five. The generation procedure was as follows. First, we prompted Claude Sonnet 4.6 to generate 1,000 words that are maximally different and occupy different semantic domains. Then we prompted Claude Opus 4.7 to generate 11 short transitive clauses about each word, following the prompt: 

\vspace{0.5cm}
\begin{quote}

Imagine that you are a creative writer and English linguist. Each word in this list describes a topic or a scene. Your job is to use this scene to create a string of connected sentences that center around the topic. Write sentences for each scene in this way: 

\begin{xlist}
    \ex Each sentence should be a simple transitive sentence that is grammatical and makes sense.
    \ex Both the subject and the object should be noun phrases starting with ``the", in the format of ``the NP".
    \ex The singularity/plurality of subjects/objects should depend on what is more common in the scene.
    \ex The verb should be in present tense and there should just be one word. Do not use verb phrases.
    \ex The verb should grammatically agree with the subject in number feature.
    \ex The object of a sentence should be the subject of the next sentence.
    \ex There are no duplicated subjects across the sentences.
    \ex Write 11 simple transitive sentences for each scene.
    \ex Make sure the 11 transitive sentences are semantically coherent and plausible according to world knowledge.
\end{xlist}

Here is 1 example:

For the theme ``marriage": The audience sees the couple. The couple hugs the parents. The parents kiss the bride. The bride loves the groom. The groom carries the wine. The wine pleases the visitors. The visitors like the hotel. The hotel hosts the wedding. The wedding attracts the relatives. The relatives greet the father. The father wipes the tears.

NOW, write those sentences and store the 11-sentence string into a string, and store the result in a dictionary in json, with the following structure \{``word":``sentence strings"\}.

\end{quote}

As in our synthetic deep-embedding dataset in the main experiment, we then programmatically converted these 11 clauses into center-embedded sentences with configurable depth. An example item set is as follows: 

\begin{exe}
    \ex \textbf{Transitive clauses for \textit{forest}:} The animals inhabit the forest. The forest shelters the trees. The trees feed the squirrels. The squirrels bury the acorns. The acorns sprout the saplings. The saplings reach the canopy. The canopy filters the sunlight. The sunlight warms the moss. The moss covers the boulders. The boulders block the trail. The trail guides the hikers.
    \begin{xlist}
    \ex The trail that the boulders block guides the hikers.
    \ex	The saplings that the acorns sprout reach the canopy.
    \ex	The trail that the boulders that the moss covers block guides the hikers.
    \ex	The saplings that the acorns that the squirrels bury sprout reach the canopy.
    \ex	The trail that the boulders that the moss that the sunlight warms covers block guides the hikers.
    \ex	The saplings that the acorns that the squirrels that the trees feed bury sprout reach the canopy.
    \ex	The trail that the boulders that the moss that the sunlight that the canopy filters warms covers block guides the hikers.
    \ex	The saplings that the acorns that the squirrels that the trees that the forest shelters feed bury sprout reach the canopy.
    \ex	The trail that the boulders that the moss that the sunlight that the canopy that the saplings reach filters warms covers block guides the hikers.
    \ex	The saplings that the acorns that the squirrels that the trees that the forest that the animals inhabit shelters feed bury sprout reach the canopy.
    \end{xlist}
\end{exe}

\subsection{Finetuning procedure}

The finetuning procedure started from pseudo-randomizing the training corpus so that a batch of five sentences proceeded with increasing embedding depth (from 1 to 5) and the corpus consisted of 2,000 batches of sentences. The topics of neighboring sentences were different to discourage the model from memorizing specific lexical sequences. GPT-2 Small was the finetuning target. It was finetuned on this 10,000 dataset using a 90/10 train–validation split. Training was conducted for up to 10 epochs with an effective batch size of 16 (batch size 4, gradient accumulation factor 4) and a maximum sequence length of 128 tokens. Validation, checkpointing, and logging were performed every 20 training steps. Early stopping with a patience of five validation evaluations was used to prevent overfitting. To identify an appropriate optimization setting for fine-tuning, we conducted a learning-rate sweep over 18 values spanning six orders of magnitude. Specifically, learning rates were selected from the set $\{1,2,5\} \times 10^{k}$, where $k \in \{-6,-5,-4,-3,-2,-1\}$, yielding values from $1 \times 10^{-6}$ to $5 \times 10^{-1}$. Each learning rate was evaluated in a separate fine-tuning run using identical training and validation splits. For each run, the checkpoint with the lowest validation cross-entropy loss was selected for downstream evaluation. All runs used a fixed random seed of 0.

To select the optimal learning rate, we generated an independent validation dataset and subjected the finetuned model checkpoint to the subject-verb agreement task. The dataset was generated from the same inventory of the transitive clauses but the main clause started from the fourth sentence in the eleven-sentence list. Recursion depths were capped at five at the maximum across the validation set. None of the validation preambles occurred in the training set or the final test set. After checking the tokenization of each verb to avoid unequal numbers of tokens between singular and plural verbs, a total of 1,313 sentences remained in the validation set. Table \ref{tab:finetuning_lr_model_optimization} reports summary performance statistics across our hyperparameter sweep. Based on these results, we selected the model finetuned a learning rate of $2 \times 10^{-5}$.

In the final evaluation, we deployed the optimized finetuned model as a participant in our subject-verb agreement task and deep embedding completion task.

\begin{table}[htbp]
\centering
\caption{Learning rate sweep results for finetuning GPT-2 Small}
\begin{tabular}{cccc}
\hline
\textbf{Learning rate} & \textbf{Best checkpoint steps} & \textbf{Best val loss} & \textbf{Validation task accuracy} \\
\hline
$1 \times 10^{-6}$ & 5,560 & 2.739 & 0.821  \\
$2 \times 10^{-6}$ & 4,720 & 2.541 & 0.884 \\
$5 \times 10^{-6}$ & 5,420 & 2.257 & 0.937 \\
$1 \times 10^{-5}$ & 5,540 & 1.958 & 0.966 \\
$2 \times 10^{-5}$ & 5,620 & 1.473 & \textbf{0.976} \\
$5 \times 10^{-5}$ & 4,520 & 0.903 & 0.968 \\
$1 \times 10^{-4}$ & 2,240 & 0.917 & 0.959 \\
$2 \times 10^{-4}$ & 1,820 & 0.912 & 0.937 \\
$5 \times 10^{-4}$ & 1,680 & 0.913 & 0.889 \\
$1 \times 10^{-3}$ & 1,660 & 0.967 & 0.861 \\
$2 \times 10^{-3}$ & 1,660 & 1.084 & 0.768 \\
$5 \times 10^{-3}$ & 1,120 & 1.877 & 0.689 \\
$1 \times 10^{-2}$ & 280 & 2.894 & 0.705 \\
$2 \times 10^{-2}$ & 20 & 3.303 & 0.688 \\
$5 \times 10^{-2}$ & 20 & 3.505 & 0.701 \\
$1 \times 10^{-1}$ & 20 & 4.070 & 0.586 \\
$2 \times 10^{-1}$ & 20 & 4.508 & 0.509 \\
$5 \times 10^{-1}$ & 60 & 5.261 & 0.573 \\
\hline
\end{tabular}
\label{tab:finetuning_lr_model_optimization}
\end{table}

\subsection{Results} \label{sec:s_finetune_result}

We subjected the chosen model checkpoint (under the learning rate of $2 \times 10^{-5}$) to the same subject-verb agreement task reported in the previous section and used mixed-effects logistic regression models to test the effect of finetuning on the subject-verb agreement task. With 26,274 data points, the model structure was as follows.
The dependent variable was the binary accuracy for an item (0 or 1). Predictors included a binary indicator for the \textit{finetuned} model (reference: pretrained only), a categorical predictor for preamble \textit{condition} (three conditions), numeric predictors for total \textit{depth} and evaluation \textit{position}, and a random intercept by semantic \textit{topic}:

\begin{quote}
    correct $\sim$ finetuned * condition * depth * position + (1 $|$ topic)
\end{quote}

We used \textit{emmeans} to test the simple effect of model type within each preamble condition, holding recursion depth and evaluation position at their sample means (6.78 and 3.40 respectively). The results are given in the main article: the finetuned GPT 2 model was significantly better across all three preamble conditions.

\begin{figure}[H]
    \centering
    \includegraphics[width=0.85\linewidth]{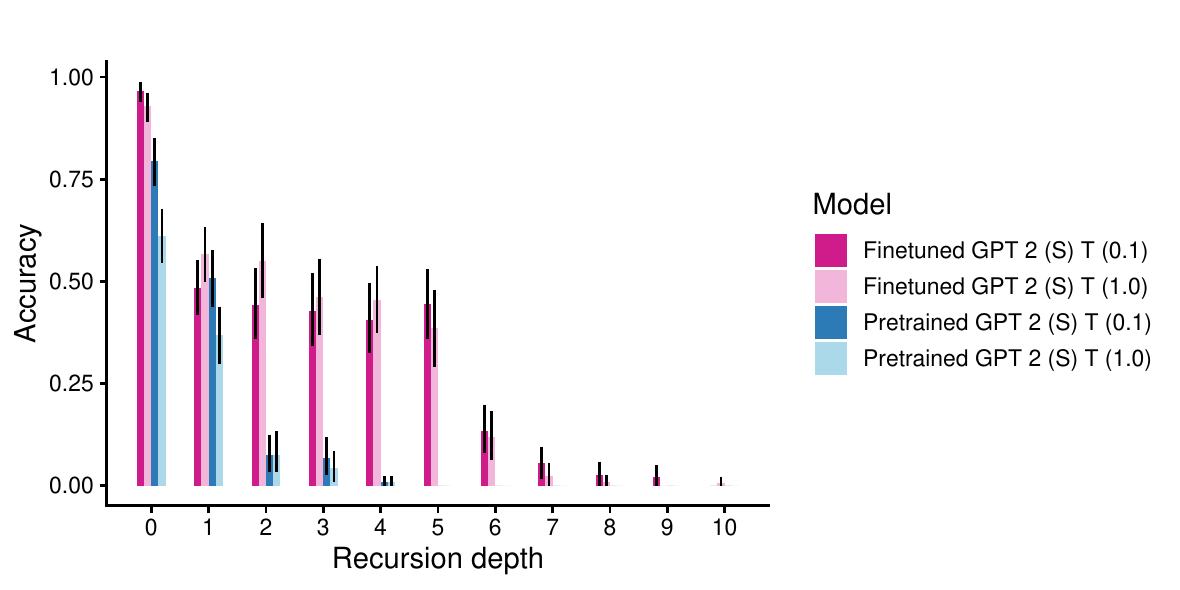}
    \caption{Finetuned and pretrained GPT 2 Small on completing deep embedding sentences in two temperatures. Clearly, the finetuned models improved substantially in generating deep embedding structures up to the maximal depth it has been exposed to. There is also an increased generalization signal at depth 6.}
    \label{fig:s_finetune_gpt2_deep_generation_twotemp}
\end{figure}

Besides the subject-verb agreement task, we also subjected pretrained and finetuned GPT-2 Small to the deep embedding completion task in Figure~\ref{fig:f3_generation}D. Figure~\ref{fig:s_finetune_gpt2_deep_generation_twotemp} shows the completion accuracy for models initiated with decoding temperatures 0.1 and 1.0. To keep the consistency of temperature choice, we selected models with temperature 0.1 to conduct the following analysis.

We ran another logistic regression model to test the effect of finetuning on deep embedding completion accuracy. Because we did not retain records of the semantic topic for each preamble in the task, no random effects were included. The structure is as follows. Here we just compared the performance of models at temperature 0.1. See Table~\ref{tab:s_stats_summary_finetune_deep_gen} for the statistical results, which shows improvement of performance resulted from finetuning as embedding depth got deeper.

\begin{quote}
    correct $\sim$ finetuned * depth 
\end{quote}

\begin{table}[H]
\centering
\caption{MELR statistical results for the effect of finetuning GPT-2 Small on deep embedding completion}
\label{tab:s_stats_summary_finetune_deep_gen}
\begin{tabular}{lrrrr}
\toprule
 & Estimate & Std. Error & $z$ value & $p$ \\
\midrule
(Intercept) & 1.442 & 0.154 & 9.34 & $< 2 \times 10^{-16}$ \\
Model type (Finetuned GPT-2 (S)) & $-0.134$ & 0.189 & $-0.71$ & 0.480 \\
Condition & $-1.577$ & 0.118 & $-13.42$ & $< 2 \times 10^{-16}$ \\
Model type (Finetuned GPT-2 (S)) $\times$ Condition & 1.058 & 0.121 & 8.76 & $< 2 \times 10^{-16}$ \\
\bottomrule
\end{tabular}
\end{table}

\section{Re-evaluating critical data samples using GPT 6 Astra and Claude Fable 5.2} \label{sec:s_astrafable}

\begin{figure}[H]
    \centering
    \includegraphics[width=0.8\linewidth]{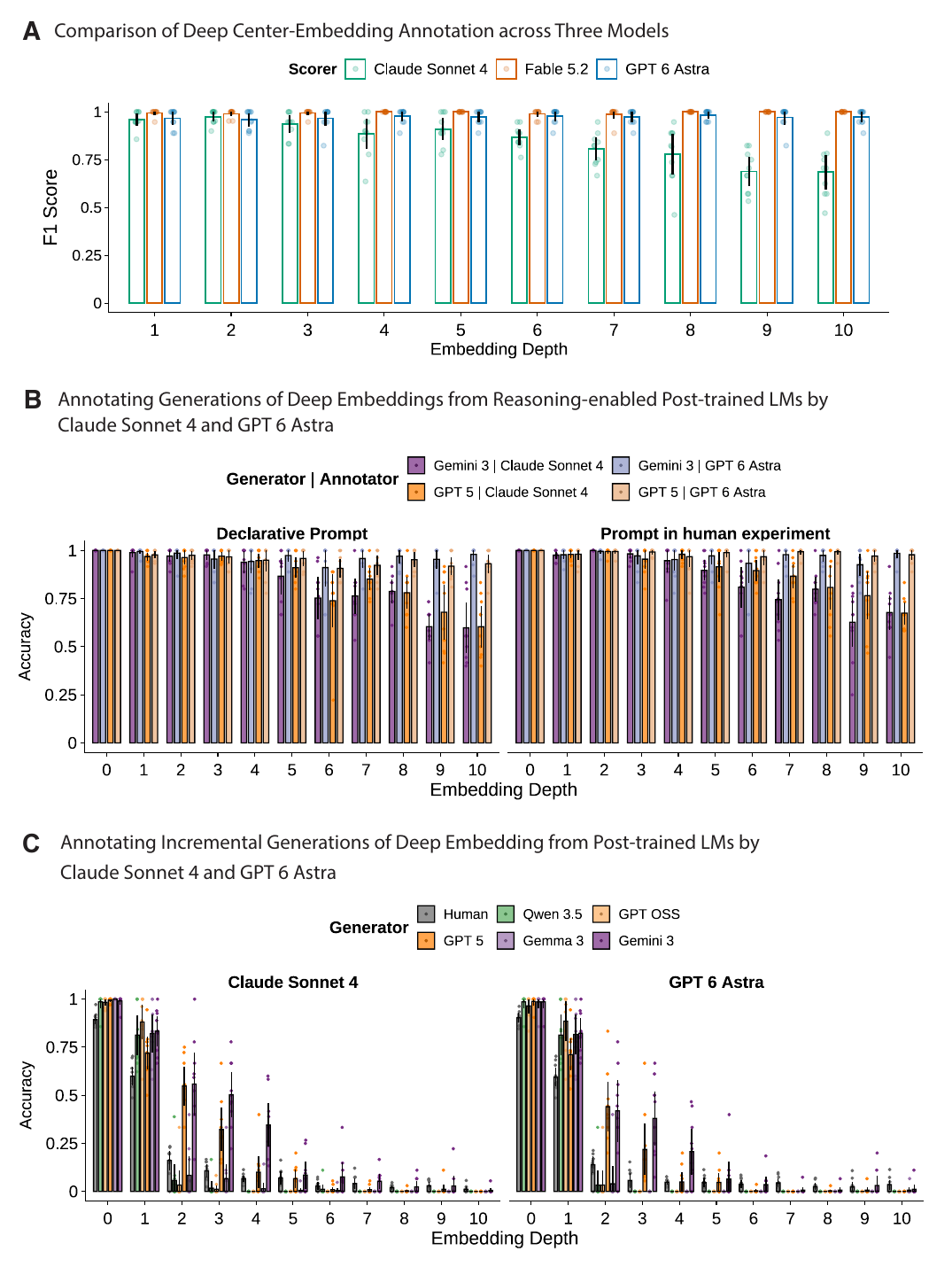}
    \caption{\textbf{A:} Scorer performance on annotating synthetic deep center-embeddings under the ``7-shot reasoning prompt'' (Aggregate F1 score: Sonnet 4 = 0.859, Fable 5.2 = 0.996, Astra = 0.974) (error bars represent 95\% confidence intervals; individual dots represent average F1 score for 10 separate groups over the 100 stimuli themes). \textbf{B:} Re-annotating deep generations from reasoning-enabled post-trained models. Compared to Figure~\ref{fig:s_flm_human_deep_generation_thinking}, GPT 6 Astra reveals a higher offline performance (aesthetics the same as A). \textbf{C:} Both Claude Sonnet 4 (the same as Figure~\ref{fig:f3_generation}D) and GPT 6 Astra reveal sharp decrease of generation accuracy at intermediate layers for human and LM participants (aesthetics the same as A). }
    \label{fig:s_astrafablecs4}
\end{figure}

This section shows that more recent LMs as of this writing (Claude Fable 5.2 and GPT 6 Astra) exceeded our running scorer Claude Sonnet 4 at annotating very deep center-embedded sentences (\textbf{Figure~\ref{fig:s_astrafablecs4}A}), supporting our claim that reasoning LMs possess the linguistic capacity to solve very deep center-embeddings. Using GPT 6 Astra to re-annotate the deep center-embeddings completed by proprietary models as participants (i.e., GPT 5 and Gemini 3) with reasoning enabled, we found that reasoning LMs' offline generation reached near-ceiling accuracy (\textbf{Figure~\ref{fig:s_astrafablecs4}B}). Nonetheless, the participant models' performance on \textit{incremental} completion of deep center-embeddings of LMs was essentially unchanged under the new scorers. As shown in \textbf{Figure~\ref{fig:s_astrafablecs4}C}, completions scored by Claude Sonnet 4 and GPT 6 Astra both showed qualitatively similar trajectories between human and LM participants---the completion accuracy revealed by both scorers quickly floored to zero around Depth 5. Results from GPT 6 Astra even show a sharper decline for post-trained models.

In sum, while post-trained LMs can solve deep center-embedding problems with advanced inference time scaling, they were still restricted at incremental decoding level. In other words, our key results do not depend on our choice of scorer.

    \printbibliography[title={Supplementary References}]
\end{refsection}

\end{document}